\RequirePackage{xcolor}
\documentclass[journal,twoside,web]{ieeecolor}
\usepackage{generic}
\usepackage{cite}
\usepackage{amsmath,amssymb,amsfonts}
\usepackage{graphicx}
\usepackage{hyperref}
\hypersetup{hidelinks}
\usepackage{booktabs,tabularx,array,placeins}

\begin{document}

\title{Diagnosing Medical Domain Adaptation in Vision-Language Models via Partial Information Decomposition}

\author{%
\makebox[\textwidth][c]{%
Zeruo~Yang, Chao~Gao, Ting-Chih~Chen, and Shujian~Yu%
}\endgraf%
\thanks{Zeruo Yang and Chao Gao contributed equally to this work.
\textit{(Corresponding author: Shujian Yu.)}}%
\thanks{Zeruo Yang is with the Center for Quantitative Biology, Peking University, Beijing, China
(e-mail: zeruoyang@stu.pku.edu.cn).}%
\thanks{Chao Gao and Ting-Chih Chen are with the
Department of Computer Science, Vrije Universiteit Amsterdam, Amsterdam, The Netherlands
(e-mail: c.gao@vu.nl; t.c.chen@vu.nl).}%
\thanks{Shujian Yu is with the Department of Artificial Intelligence, University of Macau, Macao SAR, China (e-mail: shujianyu@um.edu.mo).}
}
\maketitle
\thispagestyle{plain}
\pagestyle{plain}

\begin{abstract}
Medical domain adaptation improves the performance of
large vision--language models (LVLMs) on medical visual
question answering (VQA), yet how adaptation changes
multimodal information use remains poorly understood.
We introduce MedAdapt-PID, an information-theoretic
framework that decomposes decision-related information
into redundant, visual-unique, textual-unique, and
synergistic components. We evaluate neural BATCH and discrete BROJA,
identify reliability limitations in BATCH,
and adopt a discrete BROJA pipeline with
parameter-sensitivity and bootstrap uncertainty
analyses.We apply the framework to architecture-matched base
and medically adapted LVLMs across multiple medical
VQA benchmarks, comparing information composition
at the final output, across transformer layers,
and within prediction-correctness groups.
Our results show that medical adaptation changes
information composition without consistently increasing
total decision-related information.
On average, textual-unique information decreases
while visual--textual synergy increases, with more
consistent synergy increases in deeper layers and
among predictions corrected by adaptation.
These findings demonstrate the value of PID in
complementing accuracy-based evaluation and providing
insights into how medical adaptation reshapes
multimodal information use in LVLM decisions.
\end{abstract}


\section{Introduction}
\label{sec:introduction}

Large vision--language models (LVLMs) are increasingly
adapted to medical domains through domain-specific
vision--language pretraining~\cite{zhang2023biomedclip},
instruction tuning~\cite{li2023llavamed,sellergren2025medgemma},
and medical image--text alignment~\cite{gao2024miniinternvl}.
Such adaptation often improves performance on downstream
medical vision--language tasks, including visual question
answering (VQA), where models answer questions about
medical images using textual context and candidate answers.
However, predictive accuracy alone provides limited insight
into how medical adaptation changes model decision-making.
Understanding these changes is particularly important in
medical applications, where interpretable model behavior
is essential for evaluating reliability and supporting
clinical adoption~\cite{rudin2019stop}.

Existing interpretability approaches provide
complementary but incomplete perspectives on
multimodal information use.
Attention and attribution methods identify influential
image regions or text tokens
~\cite{chefer2021generic,selvaraju2017gradcam,sundararajan2017axiomatic},
while modality-ablation methods assess how predictions
depend on individual input sources
~\cite{goyal2017making,kim2021vilt,asadi2026mirage}.
Representation-based probing further examines what
information can be recovered from intermediate model
states~\cite{nourbakhsh2026medprob}.
However, these approaches do not provide a unified
quantitative characterization of how information
from different modalities contributes to model
decisions.

Partial information decomposition (PID)
~\cite{williams2010nonnegative} provides a principled
information-theoretic framework for characterizing
these relationships. Given visual and textual sources
and a model decision, PID decomposes their joint
mutual information into redundant, visual-unique,
textual-unique, and synergistic components.
Recent studies have applied PID to multimodal learning
and general-purpose LVLMs
~\cite{liang2023quantifying,xiu2026comprehensive,fang2026modality},
revealing how decision-related information is
distributed across modalities and their interactions.
However, the information-theoretic changes associated
with medical domain adaptation remain poorly understood.
In particular, it is unclear whether improved medical
VQA performance is accompanied by greater visual-unique
information, increased textual-unique information,
or changes in redundancy and synergy between modalities.

Moreover, investigating these changes requires reliable
PID estimation, as computationally tractable approaches
are primarily available in restricted settings, such as
low-dimensional discrete variables
~\cite{bertschinger2014quantifying,ince2017measuring}
or Gaussian models~\cite{venkatesh2023gaussian}.
For high-dimensional continuous representations in LVLMs,
existing studies commonly rely on neural estimators such
as BATCH~\cite{liang2023quantifying}, which use neural
networks to approximate the constrained PID optimization.
However, the optimization stability and numerical
reliability of such estimators have not been
systematically evaluated in LVLM applications,
raising concerns that estimation artifacts may confound
interpretations of multimodal information changes.
Discrete BROJA estimation provides an alternative,
but its sensitivity to representation choices,
discretization, and finite-sample variability
also requires careful assessment.

To address these challenges, we introduce
\emph{MedAdapt-PID}, an information-theoretic framework
for examining how medical domain adaptation reshapes
decision-related information composition in LVLMs.
We evaluate three architecture-matched base and medically
adapted model pairs across four medical VQA benchmarks,
focusing on eight model--benchmark combinations with
improved average accuracy after adaptation.
Following PID estimator reliability and robustness
assessments, we
compare PID profiles at the final output and across
transformer layers to characterize adaptation-related
changes in information composition and their
depth-dependent patterns.
We further examine prediction-correctness groups
and representative VQA cases to relate these changes
to prediction improvements and regressions.

The main contributions of this study are as follows:

\begin{itemize}

    \item We introduce MedAdapt-PID to compare
    architecture-matched base and medically adapted
    LVLMs through final-output, layerwise, and
    correctness-conditioned PID analyses.

    \item We evaluate the reliability of neural BATCH
    and the robustness of discrete BROJA, establishing
    a discrete PID analysis pipeline with sensitivity
    and bootstrap uncertainty assessments.

    \item We show that medical adaptation alters
    decision-related information composition without
    consistently increasing total information.
    On average, the proportion of textual-unique
    information decreases while visual--textual synergy
    increases, with more consistent synergy increases
    in deeper layers and among predictions corrected
    by adaptation.

\end{itemize}

\section{Related Work}
\label{sec:related_work}

\subsection{Medically Adapted Vision--Language Models and Medical VQA}

Medical LVLMs support a range of clinical tasks, including
radiology report generation, medical image classification,
ophthalmology grading, clinical question answering, and
agentic workflows~\cite{sellergren2025medgemma}.
Recent advances have primarily involved adapting
general-purpose LVLMs, such as Gemma 3~\cite{gemmateam2025gemma3},
InternVL~\cite{gao2024miniinternvl}, and
Qwen2-VL~\cite{wang2024qwen2vl}, through domain-specific
pretraining, medical visual instruction tuning, and
reinforcement learning.

HuatuoGPT-Vision~\cite{chen2024huatuogptvision} and
BioMed-Qwen2-VL~\cite{adamllm2024} employ large-scale
medical visual instruction tuning through supervised
fine-tuning (SFT), while MedGemma~\cite{sellergren2025medgemma}
combines medical visual encoder adaptation, knowledge
distillation, and reinforcement learning-based post-training.
Its post-training builds on the Gemma 3 RLHF framework,
including BOND~\cite{sessa2024bond},
WARM~\cite{rame2024warm}, and WARP~\cite{rame2024warp}.
Reasoning-oriented models, such as
MedVLM-R1~\cite{pan2025medvlmr1} and
Med-R1~\cite{lai2025medr1}, further employ group relative
policy optimization (GRPO)~\cite{shao2024deepseekmath}
with verifiable rewards to enhance medical reasoning,
motivated by evidence of the generalization advantages
of reinforcement learning over SFT~\cite{chu2025sftmemorizes}.

Medical VQA provides an important setting for evaluating
these advances, as answering medical questions often
requires integrating visual findings with medical
knowledge and question-specific context.
However, improvements in VQA accuracy do not reveal
how medical adaptation changes the use of visual and
textual information. Such gains may arise from stronger
language-side medical knowledge, improved visual
grounding, or changes in vision--language interaction.

\subsection{Multimodal Reasoning Diagnostics and Partial Information Decomposition in LVLMs}

Existing studies examine how multimodal models use visual
and textual evidence through attention and attribution
methods~\cite{chefer2021generic,selvaraju2017gradcam,sundararajan2017axiomatic},
as well as modality-ablation
approaches~\cite{goyal2017making,kim2021vilt,asadi2026mirage}.
For example, MIRAGE~\cite{asadi2026mirage} demonstrates
that LVLMs can generate confident visual descriptions
and maintain substantial benchmark performance even
when visual inputs are removed, revealing potential
visual-understanding illusions.
MM-SHAP~\cite{parcalabescu2023mmshap} uses Shapley-value
attributions to quantify the relative contributions
of visual and textual modalities.
More recently, MedProb~\cite{nourbakhsh2026medprob}
applies linear probes to frozen VLM representations
to examine medical VQA answer decodability, including
changes following medical domain adaptation.
Although these approaches characterize modality
contributions, input dependence, and recoverable
answer information, they do not directly distinguish
information unique to each modality from information
shared across modalities or arising through their
joint observation.

Partial information decomposition (PID) provides an
information-theoretic framework for decomposing the
information that multiple sources jointly carry about
a target into redundant, source-unique, and synergistic
components~\cite{williams2010nonnegative}.
Liang \emph{et al.}~\cite{liang2023quantifying}
introduced PID-based diagnostics for multimodal learning,
enabling quantitative characterization of information
interactions.
More recently, Xiu \emph{et al.}~\cite{xiu2026comprehensive}
investigated the information profiles of 26 LVLMs across
four VQA benchmarks, while
Fang \emph{et al.}~\cite{fang2026modality}
characterized task-dependent information interactions
and extended PID to video--audio--language settings
through Sensory PID.

Despite these advances, existing PID studies primarily
focus on general-purpose models, leaving the effects of
medical domain adaptation on multimodal information
composition largely unexplored.
Moreover, neural estimators such as
BATCH~\cite{liang2023quantifying}, employed in prior
LVLM analyses, require careful evaluation of optimization
reliability and marginal-constraint satisfaction.
These considerations motivate the use of reliable PID
estimation to examine information changes between
base and medically adapted LVLMs.

\section{Method}
\label{sec:method}

We introduce \emph{MedAdapt-PID}, a partial information decomposition
(PID) framework for examining how medical domain adaptation changes
information use in large vision--language models (LVLMs).

\subsection{Framework Overview}
\label{sec:method_overview}

\begin{figure*}[t]
    \centering
    \includegraphics[width=\textwidth]{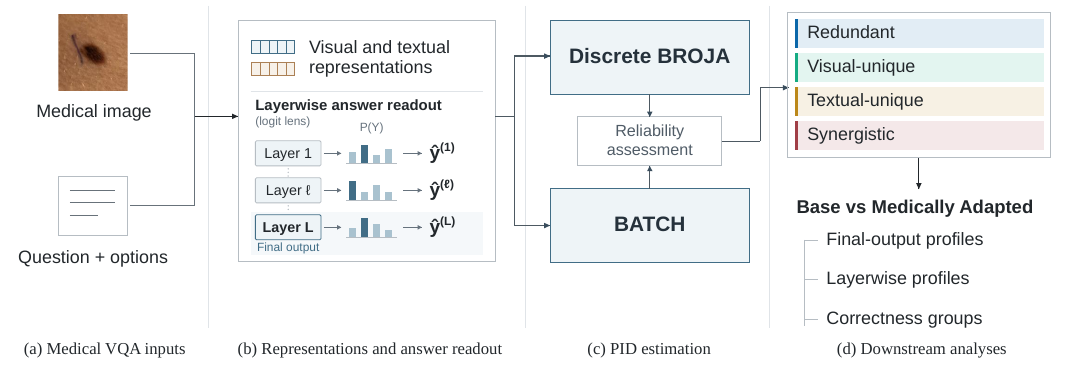}
    \caption{Overview of MedAdapt-PID.
(a) Medical VQA inputs comprise images, questions, and
candidate answers.
(b) Visual and textual representations are extracted.
The logit lens yields answer distributions and selected labels
across transformer layers, with layer $L$ corresponding to
the final output.
(c) Discrete BROJA and neural BATCH are evaluated for
reliability to guide estimator selection.
(d) PID profiles are compared between architecture-matched
base and medically adapted LVLMs at the final output,
across layers, and within groups defined by final-answer
correctness. }
    \label{fig:medadapt_framework}
\end{figure*}

As shown in Fig.~\ref{fig:medadapt_framework}, the workflow begins with medical visual
question answering (VQA) samples and architecture-matched pairs
of base and adapted models. For each model, we extract visual
and textual representations and read out answers at the final
output and across transformer layers. We evaluate discrete
BROJA and neural BATCH estimators, using reliability analyses
to guide estimator selection for subsequent analyses. We then
compare the PID profiles of the base and adapted models at the
final output, across corresponding transformer layers, and
within groups defined by final-answer correctness.

\subsection{Medical VQA Inputs}
\label{sec:method_inputs}

Let $\mathcal D=\{(v^{(i)},t^{(i)},y^{*(i)})\}_{i=1}^{N}$ denote
a medical VQA dataset, where $v^{(i)}$ is a medical image,
$t^{(i)}$ contains the question and candidate answers, and
$y^{*(i)}$ is the reference answer. Candidate answers are
represented by single-token labels drawn from a finite set
$\mathcal Y$. The same samples and candidate-answer set are
used for both models in each pair. Reference answers are used
only to evaluate accuracy and define correctness groups.

\subsection{Representations and Answer Readout}
\label{sec:method_representations_readout}
\label{sec:method_targets}

\subsubsection{Visual and textual source representations}
\label{sec:method_sources}

For sample $i$, let $E_V^{(i)}\in\mathbb R^{m_V^{(i)}\times d}$
denote the visual token embeddings projected into the
language-backbone input space, and let
$E_T^{(i)}\in\mathbb R^{m_T^{(i)}\times d}$ denote the token
embeddings of the question and candidate answers. Here, $d$ is
the hidden dimension, while $m_V^{(i)}$ and $m_T^{(i)}$ denote
the numbers of visual and textual tokens, respectively.
We obtain the source vectors by mean pooling:
\begin{equation}
\begin{aligned}
\mathbf x_V^{(i)}&=\operatorname{MeanPool}\!\left(E_V^{(i)}\right),\\
\mathbf x_T^{(i)}&=\operatorname{MeanPool}\!\left(E_T^{(i)}\right).
\end{aligned}
\label{eq:jbhi_source_pooling}
\end{equation}
The resulting vectors $\mathbf x_V^{(i)},\mathbf x_T^{(i)}
\in\mathbb R^d$ serve as observations of the visual and textual
source variables $X_V$ and $X_T$.

\subsubsection{Final answer readout}
\label{sec:method_final_target}

Under full image--text input, let $\mathbf a^{(i)}$ denote the
next-token logits at the answer position. We retain the logits
corresponding to labels in $\mathcal Y$ and normalize them over
this set:
\begin{equation}
\widehat{\mathbf P}^{(i)}=
\operatorname{softmax}_{\mathcal Y}\!\left(\mathbf a^{(i)}\right).
\label{eq:jbhi_full_prediction}
\end{equation}
The predicted answer label is
\begin{equation}
\widehat y^{(i)}=
\underset{y\in\mathcal Y}{\arg\max}\;
\widehat P^{(i)}(y).
\label{eq:jbhi_final_target}
\end{equation}

\subsubsection{Layerwise answer readout}
\label{sec:method_layer_targets}

For intermediate layers, let
$\mathbf h^{(i,\ell)}\in\mathbb R^d$ denote the hidden state
at the answer position after transformer block
$\ell\in\{1,\ldots,L\}$ under full image--text input.
We obtain the layerwise answer distribution using the
logit lens~\cite{nostalgebraist2020logitlens}:
\begin{equation}
\widehat{\mathbf P}^{(i,\ell)}=
\operatorname{softmax}_{\mathcal Y}\!\left[
W_{\mathrm{out}}\operatorname{Norm}\!\left(
\mathbf h^{(i,\ell)}\right)\right],
\label{eq:jbhi_logit_lens}
\end{equation}
where $L$ is the number of transformer blocks,
$\operatorname{Norm}$ denotes the model's final normalization,
and $W_{\mathrm{out}}$ is its output projection. Each model
uses its own output mapping, applied consistently across layers.
The corresponding predicted answer is
\begin{equation}
\widehat y^{(i,\ell)}=
\underset{y\in\mathcal Y}{\arg\max}\;
\widehat P^{(i,\ell)}(y).
\label{eq:jbhi_layer_target}
\end{equation}

\subsection{PID Estimation}
\label{sec:method_pid}

We estimate two-source PID using discrete BROJA and neural BATCH.
Both methods concern the same categorical answer variable
$Y\in\mathcal Y$, but represent the model output differently.
Discrete BROJA uses selected answer labels and categorical
source states, whereas BATCH retains continuous source vectors
and incorporates model-derived predictive distributions over
$\mathcal Y$ under full and modality-masked inputs. We first
introduce the BROJA definition, followed by the two estimation
procedures and their reliability assessments.

\subsubsection{Two-source PID and the BROJA definition}
\label{sec:method_broja}

For a given model and readout layer, let $Y\in\mathcal Y$ denote
the categorical answer target. Two-source PID
\cite{williams2010nonnegative} decomposes the information that
the visual and textual sources jointly provide about $Y$:
\begin{equation}
\begin{aligned}
I(Y;X_V,X_T)&=R+U_V+U_T+S,\\
I(Y;X_V)&=R+U_V,\\
I(Y;X_T)&=R+U_T.
\end{aligned}
\label{eq:jbhi_pid_identity}
\end{equation}
Here, $R$ denotes redundant information, $U_V$ and $U_T$ denote
information unique to the visual and textual sources, respectively,
and $S$ denotes synergistic information available only from their
joint observation. Since these identities leave one degree of
freedom, we adopt the BROJA definition
\cite{bertschinger2014quantifying}, which determines the decomposition
through source--target marginal preservation. Let $P$ denote the joint distribution of $(X_V,X_T,Y)$. The
BROJA feasible set is:
\begin{equation}
\Delta_P=\left\{Q:
Q_{X_VY}=P_{X_VY},\;
Q_{X_TY}=P_{X_TY}\right\}.
\label{eq:jbhi_broja_marginals}
\end{equation}
The minimum joint information over this set defines the union
information:
\begin{equation}
M_{\min}=\min_{Q\in\Delta_P}I_Q(Y;X_V,X_T).
\label{eq:jbhi_union}
\end{equation}
The four PID components are then recovered as
\begin{equation}
\begin{aligned}
U_V&=M_{\min}-I_P(Y;X_T),\\
U_T&=M_{\min}-I_P(Y;X_V),\\
R&=I_P(Y;X_V)+I_P(Y;X_T)-M_{\min},\\
S&=I_P(Y;X_V,X_T)-M_{\min}.
\end{aligned}
\label{eq:jbhi_atom_recovery}
\end{equation}
Both estimators follow this definition but differ in their
source representations and approximations of the joint distribution.

\subsubsection{Discrete BROJA estimation}
\label{sec:method_discrete}

For each model--dataset combination, we standardize the visual
and textual source vectors separately, apply principal component
analysis (PCA), and cluster the resulting representations using
$k$-means. The resulting mappings $g_V$ and $g_T$ assign
categorical source states:
\begin{equation}
z_s^{(i)}=g_s\!\left(\mathbf x_s^{(i)}\right)\in\{1,\ldots,k\},
\qquad s\in\{V,T\}.
\label{eq:jbhi_discrete_sources}
\end{equation}

At layer $\ell$, the categorical source states and corresponding
selected answer labels $\widehat y^{(i,\ell)}$ define the empirical
joint distribution $\widehat P^{(\ell)}$ over
$(Z_V,Z_T,Y^{(\ell)})$ by normalized counting. The BROJA feasible set preserves both source--target marginals:
\begin{equation}
\begin{split}
\Delta_{\widehat P}^{(\ell)}=\big\{Q:\;&
Q_{Z_V,Y^{(\ell)}}=\widehat P_{Z_V,Y^{(\ell)}}^{(\ell)},\\
&Q_{Z_T,Y^{(\ell)}}=\widehat P_{Z_T,Y^{(\ell)}}^{(\ell)}
\big\}.
\end{split}
\label{eq:jbhi_empirical_marginals}
\end{equation}
Since these constraints preserve the target marginal,
minimizing $I_Q(Y^{(\ell)};Z_V,Z_T)$ is equivalent to
maximizing $H_Q(Y^{(\ell)}\mid Z_V,Z_T)$.
Following the discrete BROJA formulation
\cite{liang2023quantifying}, we define
\begin{equation}
\widetilde Q(z_V,z_T,y)
=\frac{Q_{Z_V,Z_T}(z_V,z_T)}{|\mathcal Y|},
\end{equation}
and obtain the optimal coupling through the convex
relative-entropy problem:
\begin{equation}
Q^\star\in
\underset{Q\in\Delta_{\widehat P}^{(\ell)}}{\arg\min}
\;D_{\mathrm{KL}}\!\left(Q\,\|\,\widetilde Q\right).
\label{eq:jbhi_discrete_optimization}
\end{equation}
The resulting
$M_{\min}^{(\ell)}=I_{Q^\star}(Y^{(\ell)};Z_V,Z_T)$,
together with the empirical mutual information values,
is substituted into \eqref{eq:jbhi_atom_recovery} to recover
the four PID components.

We assess sensitivity to PCA dimensionality and cluster count
by comparing the resulting layerwise PID profiles. For two
configurations $u$ and $v$, their profile distance is defined as
\begin{equation}
D(u,v)=\frac{1}{4}\sum_{a\in\{R,U_V,U_T,S\}}
\sqrt{\frac{1}{L}\sum_{\ell=1}^{L}
\left(a_u^{(\ell)}-a_v^{(\ell)}\right)^2},
\label{eq:jbhi_profile_distance}
\end{equation}
where $a_u^{(\ell)}$ denotes the absolute information value
of component $a$ under configuration $u$ at layer $\ell$. 

Sampling uncertainty is assessed using paired bootstrap
resampling. The same resampled indices are applied to both
models, and PID is re-estimated from the resulting empirical
joint distributions. The discretization mappings remain fixed
across replicates, and confidence intervals are obtained from
the bootstrap percentiles.

\subsubsection{Neural BATCH estimation}
\label{sec:method_batch}

BATCH~\cite{liang2023quantifying} uses auxiliary neural
encoders to estimate PID from continuous visual and textual
source vectors and model-derived predictive distributions
over the categorical target $Y\in\mathcal Y$.
We divide each dataset into a profiling split for training
the encoders and estimating Gaussian masking statistics,
and an evaluation split for assessing the estimator loss.

To construct a masked input, we retain one modality and
replace the token embeddings of the other modality with
Gaussian noise. Each replacement token for modality
$s\in\{V,T\}$ is sampled independently:
\begin{equation}
\widetilde{\mathbf e}_{s,r}^{(i)}\sim
\mathcal N\!\left(\boldsymbol\mu_s,
\operatorname{diag}(\boldsymbol\sigma_s^2)\right),
\label{eq:jbhi_gaussian_mask}
\end{equation}
where $r$ indexes the tokens. The coordinate-wise mean
$\boldsymbol\mu_s$ and standard deviation
$\boldsymbol\sigma_s$ are estimated from the profiling split
for each model--dataset combination. The replacement span
preserves the original sequence length and token positions. Full vision--text input ($\mathrm{VT}$), masked text
($\mathrm V$), and masked vision ($\mathrm T$) produce
predictive distributions over $\mathcal Y$:
\begin{equation}
\begin{aligned}
\widehat P_{\mathrm{VT}}^{(i)}(y)
 &=P_\theta(y\mid E_V^{(i)},E_T^{(i)}),\\
\widehat P_{\mathrm V}^{(i)}(y)
 &=P_\theta(y\mid E_V^{(i)},\widetilde E_T^{(i)}),\\
\widehat P_{\mathrm T}^{(i)}(y)
 &=P_\theta(y\mid\widetilde E_V^{(i)},E_T^{(i)}),
\end{aligned}
\label{eq:jbhi_three_way}
\end{equation}
where $\theta$ denotes the LVLM parameters. All distributions
are normalized over $y\in\mathcal Y$, with
$\widehat{\mathbf P}_{\mathrm{VT}}^{(i)}
=\widehat{\mathbf P}^{(i)}$ from
\eqref{eq:jbhi_full_prediction}. For layerwise estimation,
the logit-lens readout in \eqref{eq:jbhi_logit_lens} is applied
under each input condition, yielding
$\widehat{\mathbf P}_c^{(i,\ell)}$ for
$c\in\{\mathrm{VT},\mathrm V,\mathrm T\}$.
The masked predictions approximate single-modality responses
under the specified replacement procedure. 

At each layer, two neural encoders with parameters $\phi$
parameterize a batchwise candidate coupling using the
continuous source vectors and auxiliary predictive
distributions. Sinkhorn normalization approximately enforces
the prescribed visual--target and textual--target marginal
constraints. The encoder parameters $\phi$ are optimized to
approximate the BROJA minimum.

We assess BATCH reliability in terms of optimization
improvement and numerical feasibility. For optimization, we select parameter states separately
using profiling loss and evaluation loss, with the randomly
initialized state included as a candidate under both criteria.
Improvement is measured by the reduction in the corresponding
loss from initialization to the selected state. For each selected state, numerical feasibility is assessed
through the source--target marginal residuals:
\begin{equation}
r_V=\|Q_{VY}-m_V\|_1,\qquad
r_T=\|Q_{TY}-m_T\|_1,
\label{eq:jbhi_batch_residual}
\end{equation}
where $Q_{VY}$ and $Q_{TY}$ are the candidate coupling's
marginals, and $m_V$ and $m_T$ are the prescribed
batch-indexed marginals. A coupling is considered feasible
when both residuals are at most the prescribed tolerance
$\tau_{\mathrm m}$ and the Sinkhorn iterations satisfy the
convergence criterion within the iteration limit.

\subsection{Downstream Analyses}
\label{sec:method_comparison}

We compare prediction accuracy and PID profiles between base
and medically adapted models, expressing changes as medically
adapted minus base.

\subsubsection{Prediction accuracy and correctness groups}
\label{sec:method_accuracy}
\label{sec:method_correctness}

Prediction accuracy is the percentage of final answers that
match the reference labels.
We report the equally weighted mean of the accuracies on
the profiling and evaluation splits.
Accuracy changes are reported in percentage points. For each model pair, we divide samples into
\emph{Both correct}, \emph{Adapted only}, \emph{Base only},
and \emph{Both wrong} according to the two models'
final-answer correctness.

\subsubsection{PID profile comparisons}
\label{sec:method_final_profiles}
\label{sec:method_layer_profiles}

Each PID profile is summarized by total information
$I_{\mathrm{tot}}^{(\ell)}$, defined as the sum of the four
PID components, and the percentage $p_a^{(\ell)}$ of each
component $a\in\{R,U_V,U_T,S\}$ in the total.
Component percentages are computed when total information
is positive.
Information quantities and their changes are reported in bits,
and changes in component percentages in percentage points.

We compare profiles at the final output and at corresponding
transformer layers within each model pair.
These comparisons are conducted both overall and within
correctness groups, with PID estimated separately for each
model on the same samples in each analysis. Layer positions are normalized as $\rho=\ell/L$ for
comparisons across models with different depths, where
$\ell$ is the layer index and $L$ is the number of
transformer blocks.
Within each model--benchmark combination, we summarize
depth-dependent changes by averaging layerwise differences
over the second quarter ($Q_2:0.25<\rho\leq0.50$)
and final quarter ($Q_4:0.75<\rho\leq1.00$)
of normalized depth.

Final-output and interval-averaged PID changes are summarized
with equal weights across model--benchmark combinations.
Two-sided Wilcoxon signed-rank tests are used to assess
paired changes across model--benchmark combinations.

\section{Experiments and Results}
\label{sec:experiments}

\subsection{Experimental Setup}
\label{sec:exp_implementation}

\subsubsection{Models}
\label{sec:exp_models}

We compare three architecture-matched pairs of base and medically
adapted LVLMs to examine changes in information use while
controlling for differences in model structure.
The pairs are
(i) Gemma-3-4B-IT~\cite{gemmateam2025gemma3} and
MedGemma-4B-IT~\cite{sellergren2025medgemma},
(ii) InternVL2-2B and
Mini-InternVL2-2B-DA-Medical~\cite{gao2024miniinternvl},
and (iii) Qwen2-VL-2B-Instruct~\cite{wang2024qwen2vl} and
BioMed-Qwen2-VL-2B-Instruct~\cite{adamllm2024}.
All LVLM parameters remain fixed during the experiments.
Model specifications and medical adaptation details are
summarized in supplementary materials.

\subsubsection{Datasets and Analysis Sets}
\label{sec:exp_datasets}
\label{sec:exp_analysis_sets}

We evaluate these model pairs on four medical VQA benchmarks
spanning diverse image sources, biomedical tasks, and answer
formats.
SLAKE~\cite{liu2021slake} pairs radiological images with
questions about anatomy, abnormalities, and medical knowledge.
VQA-RAD~\cite{lau2018vqarad} contains clinician-authored
questions about radiological findings.
PMC-VQA~\cite{zhang2023pmcvqa} derives questions from figures
in biomedical articles, including radiology, pathology, and
microscopy images, as well as scientific plots.
OmniMedVQA~\cite{hu2024omnimedvqa} covers multiple medical
imaging modalities, anatomical regions, and clinical specialties. 

We retain English yes/no questions from SLAKE and yes/no
questions from VQA-RAD, and use four-option questions from
PMC-VQA and the publicly accessible subset of OmniMedVQA.
After image and answer-format filtering, the analysis sets
contain 355 SLAKE and 251 VQA-RAD samples, together with
3,000 randomly selected PMC-VQA and 4,085 OmniMedVQA
image--question pairs. For BATCH, each analysis set is divided into profiling and
evaluation splits at an approximately 80:20 ratio,
stratified by reference-answer label.
Discrete BROJA uses the complete analysis set.
Dataset filtering and sample distributions are detailed in
supplementary materials.

\subsubsection{Inference Configuration}
\label{sec:exp_inference}

We use Transformers~\cite{wolf2020transformers} for LVLM
inference and Datasets~\cite{lhoest2021datasets} for data
processing. Inference is performed on a server equipped
with two AMD EPYC 9654 (Genoa) CPUs and a single NVIDIA
A100 GPU, using a batch size of 32.
Each model uses its associated image processor and prompt
template.

\subsection{PID Estimator Reliability and Robustness}
\label{sec:exp_reliability}

\subsubsection{BATCH Reliability}

We evaluate BATCH across all transformer layers of the six
models on SLAKE and VQA-RAD, yielding 344 estimation tasks.
BATCH employs two modality-specific multilayer perceptrons
(MLPs), each comprising three hidden layers of width 32
with ReLU activations and producing a 10-dimensional
embedding per answer class.
The auxiliary encoders are optimized for eight epochs
using Adam, with a batch size of 256 and a constant
learning rate of $10^{-3}$.
A minimum loss-improvement threshold of $10^{-5}$ is
applied for parameter-state selection.
Marginal-preservation and Sinkhorn convergence tolerances
are both set to $10^{-2}$, with zero relative tolerance
for marginal preservation and a maximum of 500
Sinkhorn iterations.

As summarized in Table~\ref{tab:exp_batch_audit},
70 tasks (20.3\%) yield all-zero PID estimates.
Among the remaining 274 tasks, only 53 (19.3\%) and
42 (15.3\%) achieve the prescribed loss improvement
under profiling- and evaluation-loss selection,
respectively.
Furthermore, only 87 tasks (31.8\%) satisfy the numerical
feasibility criteria, while 187 (68.2\%) fail the
marginal-preservation or convergence checks.
These results indicate limited optimization improvement
and frequent numerical infeasibility, restricting the
reliability of BATCH estimates under the evaluated conditions.
Detailed optimization trajectories and numerical diagnostics
are provided in the supplementary materials.

\begin{table}[t]
\centering
\caption{BATCH optimization and numerical feasibility
across 344 layerwise estimation tasks.}
\label{tab:exp_batch_audit}
\small
\setlength{\tabcolsep}{2.5pt}
\renewcommand{\arraystretch}{1.05}
\begin{tabular*}{\linewidth}{@{\extracolsep{\fill}}lrr@{}}
\toprule
Diagnostic & Tasks & Proportion \\
\midrule
All-zero PID outputs & 70/344 & 20.3\% \\
Nonzero PID outputs & 274/344 & 79.7\% \\
\midrule
Profiling-loss improvement & 53/274 & 19.3\% \\
Evaluation-loss improvement & 42/274 & 15.3\% \\
\midrule
Numerical feasibility passed & 87/274 & 31.8\% \\
Numerical feasibility failed & 187/274 & 68.2\% \\
\bottomrule
\end{tabular*}
\end{table}

\subsubsection{Discrete BROJA Robustness}

We assess discrete BROJA using Gemma-3-4B and MedGemma-4B
on SLAKE and VQA-RAD, examining nine combinations of
PCA dimensions $d_{\mathrm{PCA}}\in\{40,80,160\}$ and
cluster counts $k\in\{8,16,32\}$. All configurations yield numerically feasible decompositions.
Despite variations in absolute information values, the
relative PID composition, adaptation-related differences,
and main layerwise patterns remain broadly consistent
across discretization settings.
Detailed sensitivity results are provided in
supplementary materials.

\subsubsection{Comparison of BATCH and Discrete BROJA}

\begin{figure}[t]
\centering
\includegraphics[width=\linewidth]
    {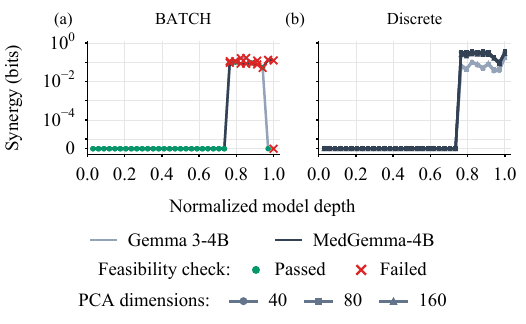}
\caption{Comparison of layerwise synergy estimates from
BATCH and discrete BROJA for Gemma-3-4B and MedGemma-4B
on SLAKE.
(a) BATCH estimates, with red crosses indicating
numerically infeasible solutions.
(b) Discrete BROJA estimates with $k=16$ and PCA
dimensions of 40, 80, and 160.
Synergy is measured in bits against normalized
transformer depth $\rho=\ell/L$.}
\label{fig:exp_estimators}
\end{figure}

Fig.~\ref{fig:exp_estimators} compares layerwise synergy
estimates from the two estimators on SLAKE.
Both show near-zero synergy in early and intermediate
layers, followed by an increase in deeper layers.
However, many nonzero BATCH estimates fail the numerical
feasibility checks despite exhibiting smooth trajectories,
indicating that layerwise continuity alone does not
establish estimation reliability. In contrast, discrete BROJA preserves the main layerwise
trends across PCA dimensions, with MedGemma-4B showing
higher synergy than Gemma-3-4B in most deep layers.

\subsection{Final-Output PID Profiles}
\label{sec:exp_final}

Among the 12 model--benchmark combinations, we select
eight showing improved average accuracy after medical
adaptation. This selection allows us to investigate how
medical adaptation reshapes visual and textual information
use when accompanied by improved predictive performance.
The full accuracy results and selection details are provided
in supplementary materials.

Based on the estimator reliability and robustness analyses,
we employ discrete BROJA with $d_{\mathrm{PCA}}=40$
and $k=16$ for subsequent PID analyses.
Sampling uncertainty is assessed using 200 paired bootstrap
replicates, with 95\% confidence intervals obtained from
the 2.5th and 97.5th percentiles of the bootstrap estimates.

\subsubsection{Overall Information Composition}

\begin{figure}[t]
\centering
\includegraphics[width=\linewidth]
    {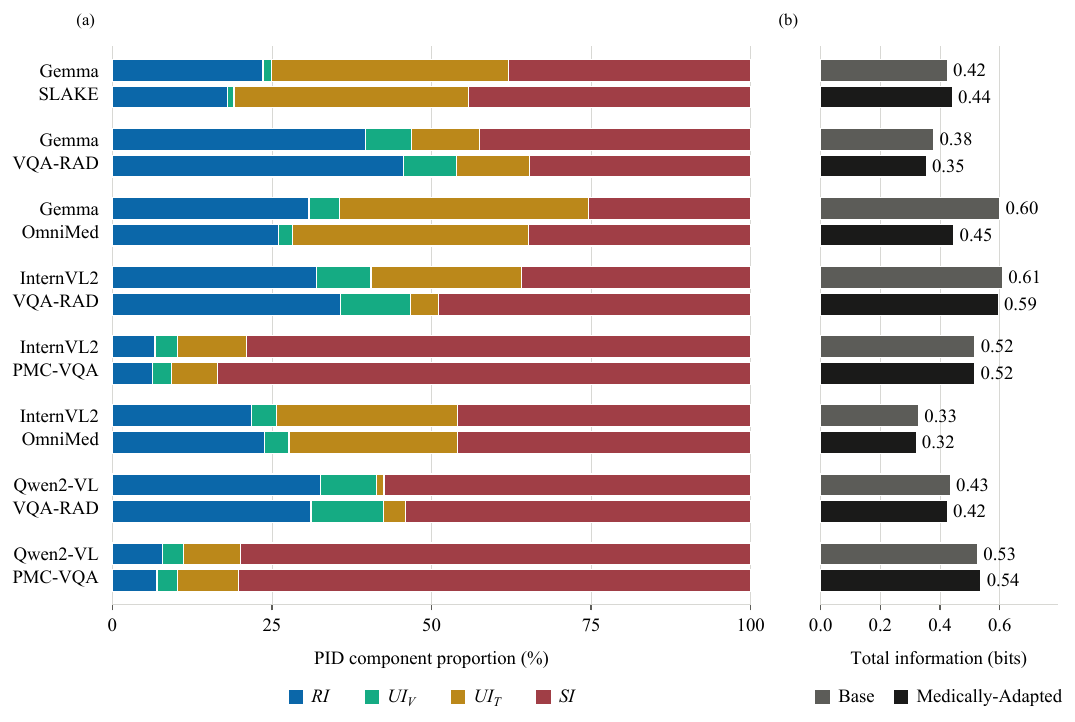}
\caption{Final-output PID profiles across the eight
model--benchmark combinations.
(a) Proportions of redundant, visual-unique,
textual-unique, and synergistic information.
(b) Total information in bits.
For each combination, the upper and lower bars represent
the base and medically adapted models, respectively.}
\label{fig:exp_final_profiles}
\end{figure}

Fig.~\ref{fig:exp_final_profiles} presents the final-output
PID profiles before and after medical adaptation.
Synergy and redundancy together account for more than
half of the total information across all 16 model--benchmark
instances. Synergy is the largest component in 13 instances,
with a mean proportion of 51.9\%, whereas visual-unique
information contributes only 1.0\%--11.3\%.
Textual-unique and redundant information also make
substantial contributions, with their relative proportions
varying across models and benchmarks.

The predominance of synergy is particularly pronounced
on PMC-VQA. The base InternVL2 and Qwen2-VL models
exhibit synergy proportions of 78.9\% and 80.0\%,
compared with 83.6\% and 80.3\% in their medically
adapted counterparts, respectively.
PMC-VQA excludes questions answerable from text alone
or lacking sufficient visual evidence during dataset
construction. This filtering process favors questions
requiring joint visual--textual interpretation and may
partly explain the high synergy proportions observed
on this benchmark.
Absolute PID estimates and bootstrap confidence intervals
are provided in the supplementary materials.

\subsubsection{Changes After Medical Adaptation}

We next examine changes in the total amount and relative
composition of decision-related information.
As shown in Table~\ref{tab:exp_final_changes},
total information decreases in six combinations and
increases in two, with a mean change of $-0.023$ bits.
This overall change is not statistically significant
($p=0.313$). In contrast, the PID composition shows an average shift
toward synergy. The synergy proportion increases by
2.82 percentage points (pp), accompanied by a 2.97 pp
decrease in the textual-unique proportion.
Redundancy and visual-unique information exhibit smaller
average changes of $-0.16$ and $+0.31$ pp, respectively.
These findings suggest that medical adaptation may alter
the composition of decision-related information without
substantially increasing its total amount.

\begin{table}[t]
\centering
\caption{Final-output changes in total information and PID
component proportions after medical adaptation.}
\label{tab:exp_final_changes}
\small
\setlength{\tabcolsep}{2.5pt}
\renewcommand{\arraystretch}{1.05}
\begin{tabular*}{\linewidth}{@{\extracolsep{\fill}}llrrrrr@{}}
\toprule
Model & Dataset
& $\Delta I_{\mathrm{tot}}$
& $\Delta p_R$
& $\Delta p_{U_V}$
& $\Delta p_{U_T}$
& $\Delta p_S$ \\
\midrule
Gemma & SLAKE
& $+0.017$ & $-5.51$ & $-0.39$ & $-0.42$ & $+6.32$ \\
& VQA-RAD
& $-0.025$ & $+5.94$ & $+1.08$ & $+0.85$ & $-7.87$ \\
& OmniMed
& $-0.154$ & $-4.74$ & $-2.56$ & $-2.09$ & $+9.39$ \\
& Mean
& $-0.054$ & $-1.44$ & $-0.62$ & $-0.55$ & $+2.61$ \\
\midrule
InternVL2 & VQA-RAD
& $-0.014$ & $+3.78$ & $+2.36$ & $-19.23$ & $+13.10$ \\
& PMC-VQA
& $-0.000$ & $-0.40$ & $-0.46$ & $-3.79$ & $+4.64$ \\
& OmniMed
& $-0.008$ & $+2.05$ & $-0.15$ & $-1.88$ & $-0.03$ \\
& Mean
& $-0.008$ & $+1.81$ & $+0.58$ & $-8.30$ & $+5.90$ \\
\midrule
Qwen2-VL & VQA-RAD
& $-0.010$ & $-1.54$ & $+2.63$ & $+2.22$ & $-3.31$ \\
& PMC-VQA
& $+0.011$ & $-0.88$ & $+0.00$ & $+0.58$ & $+0.30$ \\
& Mean
& $+0.001$ & $-1.21$ & $+1.32$ & $+1.40$ & $-1.51$ \\
\midrule
\multicolumn{2}{@{}l}{\textbf{Overall mean}}
& $\mathbf{-0.023}$
& $\mathbf{-0.16}$
& $\mathbf{+0.31}$
& $\mathbf{-2.97}$
& $\mathbf{+2.82}$ \\
\bottomrule
\end{tabular*}
\par\smallskip
\begin{minipage}{\linewidth}
\footnotesize
Changes are medically adapted minus base.
$\Delta I_{\mathrm{tot}}$ is in bits; component-proportion
changes are in percentage points.
Family and overall means equally weight the corresponding
model--benchmark combinations.
OmniMed denotes OmniMedVQA.
$-0.000$ indicates a negative value rounded to three decimal places.
\end{minipage}
\end{table}

However, the direction and magnitude of these changes
vary across models and benchmarks.
InternVL2 exhibits the largest family-average increase
in synergy (+5.90 pp) and decrease in textual-unique
information ($-8.30$ pp).
Gemma shows smaller changes in the same directions,
whereas Qwen2-VL exhibits the opposite average pattern.
Only four of the eight combinations show both increased
synergy and decreased textual-unique information. This heterogeneity is particularly evident on VQA-RAD,
where all three medically adapted models achieve higher
accuracy but exhibit different PID changes.
Synergy increases for InternVL2 but decreases for
Gemma and Qwen2-VL.
These contrasting patterns indicate that improved
prediction performance can accompany different changes
in multimodal information composition.

\subsubsection{Correctness-Group Comparisons}

To further examine the relationship between information
composition and prediction outcomes, we compare PID
profiles across the four correctness groups. More pronounced changes occur in the Adapted-only group,
which contains questions corrected by medical adaptation.
As shown in Table~\ref{tab:exp_final_correctness},
the synergy proportion increases by 5.49 pp
($p=0.016$), while the
textual-unique proportion decreases by 5.95 pp
($p=0.039$).
Both changes occur together in seven of the eight
model--benchmark combinations. The Both-correct group exhibits smaller changes in the
same directions, whereas the Base-only group shows
decreased synergy and increased textual-unique information.
The Both-wrong group displays a less consistent pattern.
Changes in component proportions in these three groups
do not reach statistical significance.

\begin{table}[t]
\centering
\caption{Correctness-conditioned changes in final-output
PID component proportions after medical adaptation.}
\label{tab:exp_final_correctness}
\small
\setlength{\tabcolsep}{2.5pt}
\renewcommand{\arraystretch}{1.05}
\begin{tabular*}{\linewidth}{@{\extracolsep{\fill}}lrrrrc@{}}
\toprule
Group
& $\Delta p_R$
& $\Delta p_{U_V}$
& $\Delta p_{U_T}$
& $\Delta p_S$
& Count \\
\midrule
Both correct
& $+0.39$ & $-0.41$ & $-2.75$ & $+2.77$ & 5/8 \\
Adapted only
& $-1.46$ & $+1.92$ & $-5.95$ & $+5.49$ & 7/8 \\
Base only
& $-6.28$ & $+4.16$ & $+3.47$ & $-1.35$ & 3/8 \\
Both wrong
& $+2.09$ & $-6.70$ & $+3.15$ & $+1.46$ & 1/8 \\
\bottomrule
\end{tabular*}
\par\smallskip
\begin{minipage}{\linewidth}
\footnotesize
Values indicate changes in component proportions (pp),
averaged equally across the eight combinations.
Count denotes combinations with both
$\Delta p_{U_T}<0$ and $\Delta p_S>0$.
\end{minipage}
\end{table}

These findings suggest that performance improvements
following medical adaptation may be associated with
a greater relative contribution of joint visual--textual
information to model decisions, particularly for
questions corrected by adaptation.

\subsection{Layerwise PID Profiles}
\label{sec:exp_layerwise}

We extend the PID analysis to corresponding transformer
layers of the same eight model--benchmark combinations
to examine how adaptation-related changes evolve with
model depth.
To avoid unstable proportions at layers with negligible
total information, PID component proportions are compared
only where both models exceed 0.01 bits of total information,
while absolute information values are analyzed across
all layers.
We examine the layerwise information composition,
depth-dependent changes, and their relationship with
prediction correctness.

\subsubsection{Layerwise Information Composition}

\begin{figure*}[t]
\centering
\includegraphics[width=\textwidth]
    {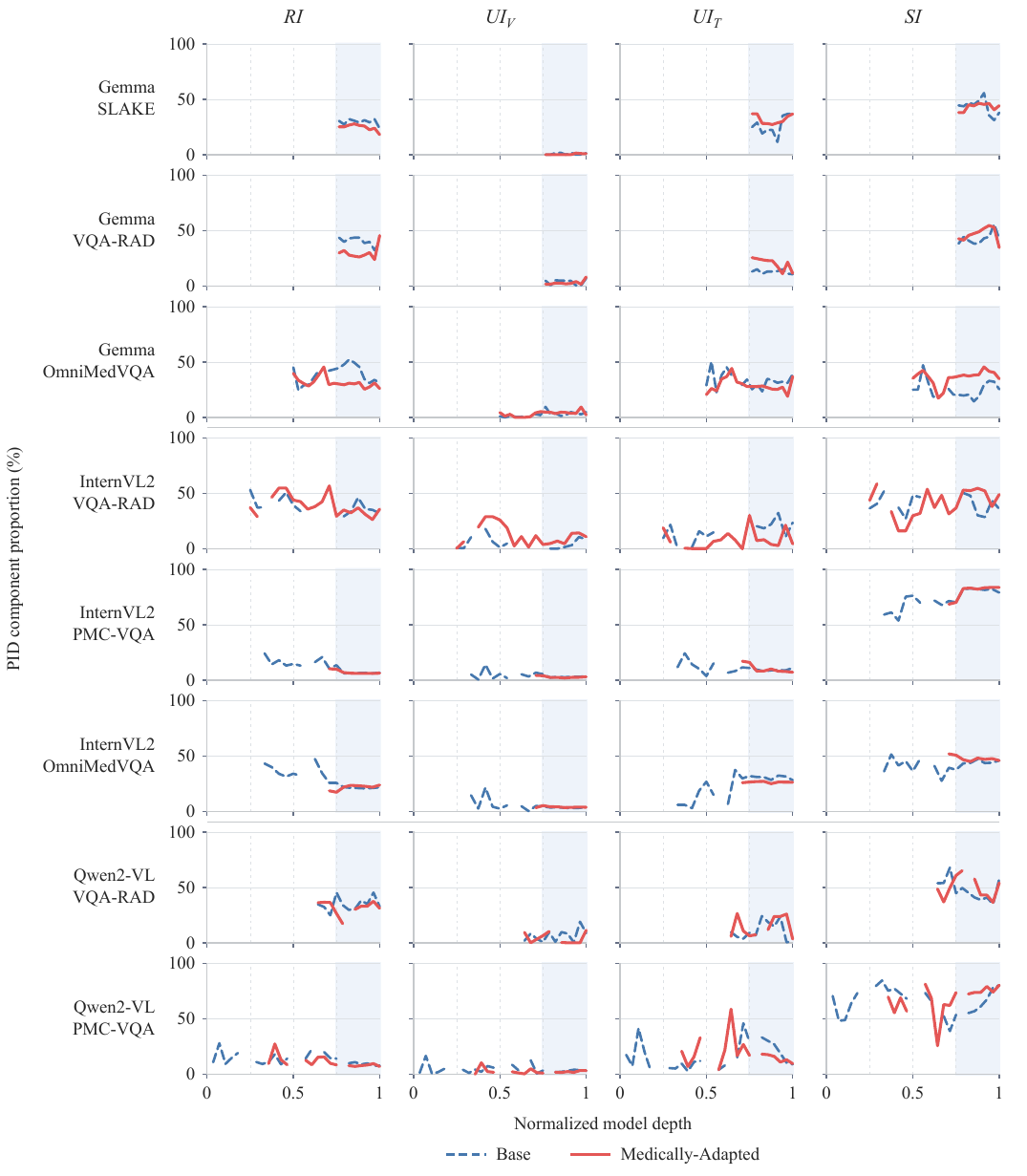}
\caption{Layerwise PID component proportions across
the eight model--benchmark combinations.
Columns show redundancy, visual-unique information,
textual-unique information, and synergy.
Dashed blue and solid red curves represent the base
and medically adapted models, respectively.
Shading indicates the deep-layer interval $Q_4$.
Component proportions are displayed where both models
exceed 0.01 bits of total information.}
\label{fig:exp_layerwise}
\end{figure*}

Fig.~\ref{fig:exp_layerwise} presents the evolution of
PID component proportions across transformer layers.
The profiles vary across model families and benchmarks,
both in the depth at which substantial decision-related
information emerges and in the subsequent component
trajectories. On PMC-VQA, InternVL2 maintains a high synergy proportion
throughout the later layers, with similar patterns before
and after adaptation. In contrast, Qwen2-VL exhibits
greater variation across depth, with synergy decreasing
in some intermediate layers before recovering toward
the output.
Adaptation-related differences also vary across layers.
For example, MedGemma exhibits higher synergy proportions
than Gemma-3-4B in part of the deep layers on VQA-RAD,
but a lower proportion at the final output.
These patterns indicate that final-output PID profiles
alone may not fully capture adaptation-related changes
in information composition across transformer depth.

\subsubsection{Intermediate- and Deep-Layer Changes}

We compare adaptation-related information changes in
$Q_2$ and $Q_4$, as defined in
Section~\ref{sec:method_layer_profiles}.
Table~\ref{tab:exp_depth_summary} reveals contrasting
patterns across the two intervals.
In $Q_2$, total information and synergy show mean
decreases of 0.062 and 0.036 bits, respectively, with
no increases across the eight combinations.
In contrast, $Q_4$ exhibits average increases of
0.117 bits in total information (6/8 combinations)
and 0.071 bits in synergy (8/8 combinations),
both statistically significant ($p<0.05$). The deep-layer information composition also shifts
toward synergy, with its proportion increasing by
6.02 percentage points (pp), accompanied by a
4.39 pp reduction in redundancy.
Both changes occur in seven of the eight combinations
and are statistically significant ($p<0.05$), whereas
the visual-unique and textual-unique proportions show
smaller average changes.

These findings indicate that adaptation-related increases
in synergy are concentrated in deeper transformer layers
and involve changes in both absolute information and
relative composition. Detailed results are provided in supplementary materials.

\begin{table}[t]
\centering
\caption{Changes in absolute information and PID component
proportions across transformer depth.}
\label{tab:exp_depth_summary}
\small
\setlength{\tabcolsep}{2.5pt}
\renewcommand{\arraystretch}{1.05}

\begin{tabular*}{\linewidth}{@{\extracolsep{\fill}}lcc@{}}
\toprule
\multicolumn{3}{c}{\textit{Absolute information changes (bits)}} \\
\midrule
Interval & $\Delta I_{\mathrm{tot}}$ & $\Delta S$ \\
\midrule
$Q_2$ & $-0.062$ (0/8) & $-0.036$ (0/8) \\
$Q_4$ & $+0.117$ (6/8) & $+0.071$ (8/8) \\
\bottomrule
\end{tabular*}

\par\vspace{6pt}

\begin{tabular*}{\linewidth}{@{\extracolsep{\fill}}cccc@{}}
\toprule
\multicolumn{4}{c}{\textit{$Q_4$ component proportion changes (pp)}} \\
\midrule
$\Delta p_R$ & $\Delta p_{U_V}$
& $\Delta p_{U_T}$ & $\Delta p_S$ \\
\midrule
$-4.39$ (1/8) & $-0.18$ (3/8)
& $-1.45$ (3/8) & $+6.02$ (7/8) \\
\bottomrule
\end{tabular*}

\par\smallskip
\begin{minipage}{\linewidth}
\footnotesize
Values are mean changes across eight model--benchmark
combinations. Parentheses indicate the number of
combinations with positive changes.
Component proportions are reported only for $Q_4$
because of low total information in $Q_2$.
\end{minipage}
\end{table}

\subsubsection{Correctness-Group Comparisons}

\begin{figure}[t]
\centering
\includegraphics[width=\linewidth]
    {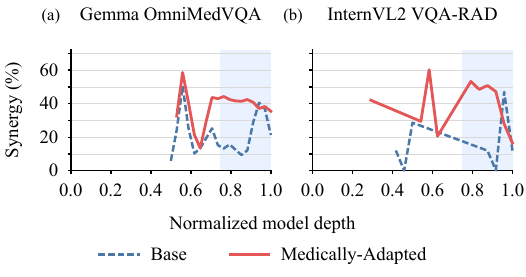}
\caption{Layerwise synergy proportions in the
Adapted-only group.
(a) Gemma-3-4B and MedGemma-4B on OmniMedVQA
($n=991$).
(b) InternVL2 and Mini-InternVL-Med on VQA-RAD
($n=56$).
Dashed blue and solid red curves represent the base
and medically adapted models, respectively.
Shading indicates the deep-layer interval $Q_4$.}
\label{fig:exp_corrected_layers}
\end{figure}

We further examine deep-layer PID changes across the
four groups defined by final-answer correctness.
As shown in Table~\ref{tab:exp_condition_changes},
the Adapted-only group exhibits the largest increase
in $Q_4$ synergy proportion, averaging 16.40 pp across
the eight combinations.
Synergy increases in seven combinations, accompanied
by an average reduction of 8.47 pp in redundancy.
Both changes are statistically significant
($p<0.05$). Fig.~\ref{fig:exp_corrected_layers} illustrates this
pattern for two representative model--benchmark combinations.
For Gemma on OmniMedVQA and InternVL2 on VQA-RAD,
the medically adapted models exhibit higher synergy
proportions across most deep layers among questions
corrected after adaptation.

\begin{table}[t]
\centering
\caption{Correctness-conditioned changes in PID component
proportions within the deep-layer interval $Q_4$.}
\label{tab:exp_condition_changes}
\small
\setlength{\tabcolsep}{2.5pt}
\renewcommand{\arraystretch}{1.05}
\begin{tabular*}{\linewidth}{@{\extracolsep{\fill}}lrrrrc@{}}
\toprule
Group
& $\Delta p_R$
& $\Delta p_{U_V}$
& $\Delta p_{U_T}$
& $\Delta p_S$
& Count \\
\midrule
Both correct
& $-5.20$ & $-0.34$ & $+0.52$ & $+5.02$ & 7/8 \\
Adapted only
& $-8.47$ & $-2.08$ & $-5.86$ & $+16.40$ & 7/8 \\
Base only
& $-7.78$ & $+5.21$ & $+3.10$ & $-0.53$ & 5/8 \\
Both wrong
& $+0.64$ & $-3.91$ & $-0.17$ & $+3.44$ & 5/8 \\
\bottomrule
\end{tabular*}
\par\smallskip
\begin{minipage}{\linewidth}
\footnotesize
Values indicate changes in component proportions (pp),
averaged equally across eight model--benchmark combinations.
Only $Q_4$ layers where both models exceed 0.01 bits
of total information are included.
Count denotes combinations with $\Delta p_S>0$.
\end{minipage}
\end{table}

The mean synergy proportion increase in the Adapted-only
group is more pronounced in $Q_4$ (+16.40 pp) than at
the final output (+5.49 pp).
The Both-correct group also exhibits increased deep-layer
synergy (+5.02 pp), whereas the Base-only group shows
a slight decrease ($-0.53$ pp) alongside increased
visual-unique information (+5.21 pp).
The Both-wrong group displays more heterogeneous changes.

These results suggest that the relationship between
multimodal information composition and prediction
correctness varies across transformer depth.
In particular, the stronger deep-layer synergy
proportion in the Adapted-only group indicates that
adaptation-related changes associated with prediction
correction extend beyond the final output.

\subsection{Medical VQA Case Studies}
\label{sec:exp_cases}

The correctness-conditioned analysis reveals significant
changes in synergy and textual-unique information among
predictions corrected by medical adaptation, whereas
no significant changes are observed in the Base-only
group. To contextualize these findings, we examine
representative prediction corrections and regressions,
focusing on the visual evidence and textual cues
relevant to each question.

\subsubsection{Prediction Corrections}

\begin{figure}[t]
\centering
\includegraphics[width=\linewidth]
    {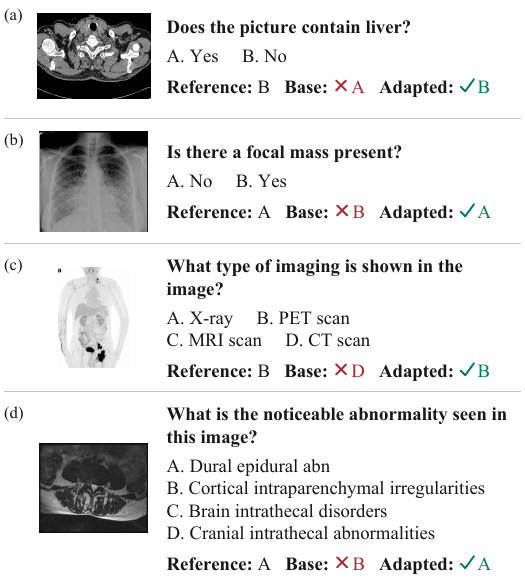}
\caption{Representative prediction corrections after
medical adaptation.
(a) SLAKE; (b) VQA-RAD; (c) PMC-VQA;
(d) OmniMedVQA.
Each panel presents the medical image, question,
candidate answers, reference answer, and predictions
from the base and medically adapted models.}
\label{fig:exp_corrected_cases}
\end{figure}

Fig.~\ref{fig:exp_corrected_cases} presents four
prediction corrections across SLAKE, VQA-RAD, PMC-VQA,
and OmniMedVQA, covering anatomical recognition,
lesion detection, imaging modality identification,
and abnormality classification. In the SLAKE and VQA-RAD examples, the base models
incorrectly predict the presence of the liver and a
focal mass, respectively, while the medically adapted
models correctly answer ``No.'' The PMC-VQA example
shows a correction from ``CT scan'' to ``PET scan,''
whereas the OmniMedVQA example changes from
``Cortical intraparenchymal irregularities'' to
``Dural epidural abn,'' matching the reference answer.

Although these questions involve different medical
concepts, accurate responses require matching
image-specific findings with the objects or attributes
specified in the question. Such evidence requirements
provide task-level context for the increased synergy
proportion observed among corrected predictions.

\subsubsection{Prediction Regressions}

\begin{figure}[t]
\centering
\includegraphics[width=\linewidth]
    {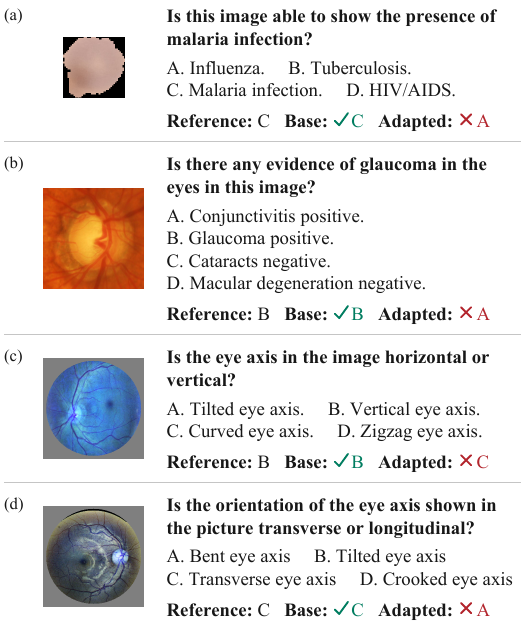}
\caption{Representative prediction regressions on
OmniMedVQA after medical adaptation.
(a)--(b) Questions containing disease-name cues.
(c)--(d) Questions containing orientation-category cues.
Each panel presents the medical image, question,
candidate answers, reference answer, and predictions
from both models.}
\label{fig:exp_regression_cases}
\end{figure}

Fig.~\ref{fig:exp_regression_cases} presents four
prediction regressions from OmniMedVQA in which
the reference answers can largely be identified
from textual cues alone.
In (a) and (b), explicit mentions of malaria and
glaucoma correspond to the correct options, yet the
medically adapted models change the base models'
correct predictions to ``Influenza'' and
``Conjunctivitis positive,'' respectively.
Similarly, the orientation terms in (c) and (d)
identify ``Vertical eye axis'' and
``Transverse eye axis,'' whereas the adapted models
select ``Curved eye axis'' and ``Bent eye axis.''
These examples illustrate prediction regressions
on questions that require little additional visual
evidence beyond the textual input.

These cases highlight that the implications of increased
visual--textual synergy depend on the evidence requirements
of individual questions. Greater synergy may be beneficial
when answering requires joint interpretation of visual and
textual information, but does not necessarily improve
predictions when textual cues alone are sufficient.

\section{Discussion}
\label{sec:discussion}

Medical domain adaptation has substantially improved
the performance of large vision--language models
(LVLMs) on medical VQA tasks. However, improved
prediction accuracy does not explain whether these
gains arise from stronger medical knowledge encoded
in language representations, more effective use of
visual evidence, or changes in vision--language
interaction. This distinction is particularly
important for evidence-based medical applications,
where reliable decisions require information use
appropriate to the clinical question. Existing
attribution and modality-ablation approaches provide
insights into input importance and modality dependence,
but do not explicitly distinguish redundant,
modality-unique, and synergistic decision-related
information. Recent PID studies have extended
information-theoretic analysis to general-purpose
LVLMs~\cite{xiu2026comprehensive,fang2026modality},
yet the effects of medical domain adaptation on
multimodal information composition remain
insufficiently understood.

This work introduces several methodological
contributions to address this gap.
First, MedAdapt-PID extends PID-based analysis to
architecture-matched base and medically adapted
LVLMs, enabling systematic comparisons of
decision-related information before and after
domain adaptation. By combining final-output,
layerwise, and correctness-conditioned analyses,
the framework characterizes not only how information
composition changes, but also where these changes
emerge and how they relate to prediction outcomes.

Second, we establish estimator reliability as a
critical component of PID-based LVLM analysis.
Previous applications have largely relied on neural
estimators such as BATCH~\cite{liang2023quantifying}.
Our systematic evaluation reveals limited optimization
improvement and frequent violations of marginal
constraints under the tested conditions, even when
the estimated layerwise profiles appear smooth.
To address these concerns, we implement a discrete
BROJA estimation pipeline with marginal-preserving
optimization, discretization-sensitivity analysis,
and bootstrap uncertainty assessment.
The resulting profiles exhibit greater consistency
across the evaluated parameter configurations,
providing a more reliable basis for the subsequent
comparisons.

Third, the framework reveals information changes
associated with medical domain adaptation that
cannot be inferred from prediction accuracy alone.
At the final output, adaptation-related improvements
are not accompanied by a consistent increase in
total decision-related information. Instead, the
average PID composition shifts toward greater
visual--textual synergy and reduced textual-unique
information, although the patterns differ across
models and benchmarks. Layerwise analysis further
shows that synergy increases are concentrated in
deeper transformer layers, rather than emerging
uniformly across model depth.
Importantly, correctness-conditioned analysis
identifies a more consistent increase in synergy
among predictions corrected by medical adaptation.
These findings suggest that improved medical VQA
performance can be accompanied by changes in the
relative contributions of visual, textual, and
joint-source information to model decisions.

The practical implications of MedAdapt-PID lie in
providing an additional perspective for evaluating
medical LVLM adaptation.
Conventional accuracy-based evaluation cannot
distinguish models that achieve similar performance
through different patterns of multimodal information
use. PID profiles offer a complementary description
of these differences, supporting comparisons across
model families, adaptation strategies, and medical
VQA benchmarks. In particular, combining PID
analysis with prediction correctness helps identify
question groups in which adaptation-related changes
in information composition are most pronounced.

The case studies further emphasize the importance
of interpreting these changes in relation to
task-specific evidence requirements.
Some corrected predictions require joint interpretation
of medical images and textual questions, whereas
some regressions occur when the textual input already
provides sufficient information for selecting the
reference answer. Consequently, the potential value
of increased visual--textual synergy depends on the
evidence required by individual questions, rather
than on synergy proportion alone.
This perspective may help guide more informative
benchmark design and model evaluation by distinguishing
visually dependent questions from those largely
answerable through textual cues.

Overall, MedAdapt-PID complements prediction accuracy
with an information-theoretic characterization of
medical domain adaptation. By integrating reliable
PID estimation, layerwise analysis, and
evidence-aware interpretation, the framework provides
a quantitative basis for investigating how medical
LVLMs organize visual and textual information during
decision-making, supporting more transparent and
task-sensitive evaluation of medical AI systems.

\section{Limitations}
Several limitations warrant consideration. First, the analysis
is restricted to three architecture-matched model pairs and
four finite-choice medical VQA benchmarks, with the main PID
comparisons focusing on combinations showing improved accuracy
after adaptation. Second, discrete BROJA estimates depend on
feature discretization and sample size, particularly for smaller
correctness-conditioned groups. Third, because medical adaptation
changes both source representations and model predictions,
differences in PID profiles cannot be attributed solely to
changes in multimodal information integration. Moreover,
layerwise analysis relies on logit-lens readouts, which may
not fully reflect the predictive information available at
intermediate layers. Future work will extend the framework
to broader medical tasks and incorporate controlled modality
interventions and alternative estimators to strengthen the
interpretation of adaptation-related information changes.

\section{Conclusion}
\label{sec:conclusion}

This study introduces MedAdapt-PID to investigate how
medical domain adaptation changes visual and textual
information use in LVLM decisions.
To support reliable analysis, we systematically evaluate
neural BATCH and discrete BROJA, identifying optimization
and numerical limitations of BATCH and establishing a
discrete estimation pipeline with robustness and uncertainty
assessment.
Across eight model--benchmark combinations with improved
accuracy, medical adaptation does not consistently increase
total decision-related information but changes its
composition, with an average increase in visual--textual
synergy and a decrease in textual-unique information.
The increase in synergy is more consistent in deeper
transformer layers and among predictions corrected by
adaptation.
Together with the case studies, these findings highlight
the importance of task-specific evidence requirements
when interpreting information changes and demonstrate
the value of PID in complementing accuracy-based
evaluation of medical LVLMs.

Future research will extend MedAdapt-PID to broader
model families, adaptation strategies, and medical tasks,
including open-ended VQA.
More reliable continuous-source PID estimators and
controlled modality interventions could help distinguish
changes in information composition from their underlying
mechanisms.
Evaluation using clinically curated benchmarks and expert
assessment may further clarify whether the observed
information patterns reflect appropriate use of medical
evidence, strengthening the connection between
information-theoretic analysis and medical AI evaluation.

\section*{References}

\clearpage
% Supplementary material
\setcounter{dbltopnumber}{3}
\renewcommand{\dbltopfraction}{0.9}
\renewcommand{\dblfloatpagefraction}{0.4}
% Keep full-width tables together on float-only pages.
\makeatletter
\setlength{\@dblfptop}{0pt}
\setlength{\@dblfpsep}{12pt}
\setlength{\@dblfpbot}{0pt plus 1fil}
\makeatother
\setcounter{section}{0}
\renewcommand{\theHsection}{supp.\arabic{section}}
\renewcommand{\theHtable}{supp.\arabic{table}}
\renewcommand{\theHfigure}{supp.\arabic{figure}}
\setcounter{table}{0}
\setcounter{figure}{0}
\renewcommand{\thetable}{S\arabic{table}}
\renewcommand{\thefigure}{S\arabic{figure}}
% MedAdapt-PID Supplementary Material -- revised to avoid duplicating the main text.
% Supplementary Tables S1--S7 and Figures S1--S3 retain their reference labels.
\section*{Supplementary Material}

This document provides details of model adaptation, benchmark construction,
sample preparation, estimator diagnostics, and numerical results underlying
the comparisons in the main manuscript.

\section{Model Architectures and Adaptation Details}
\label{supp:models}

Table~\ref{tab:exp_models} lists the matched model architectures. Within
each pair, the visual encoder architecture, modality connector, and language
backbone dimensions are retained, allowing differences in PID profiles to be
studied without varying the model architecture. 

\textit{Gemma 3 to MedGemma.}
MedGemma-4B-IT~\cite{sellergren2025medgemma} uses a medically adapted visual
encoder, MedSigLIP-400M, with the same architecture as the SigLIP-400M
encoder in Gemma-3-4B-IT~\cite{gemmateam2025gemma3}. The encoder was
trained using more than 33 million medical image--text examples alongside
a subset of the original SigLIP training data. The multimodal model then
underwent continued medical training, including knowledge distillation and
reinforcement-learning-based post-training. This is the only evaluated pair
with a dedicated medical adaptation stage for its visual encoder.

\textit{InternVL2 to Mini-InternVL-Med.}
Mini-InternVL2-2B-DA-Medical~\cite{gao2024miniinternvl} retains the
InternViT-300M visual encoder, projection module, and InternLM2-1.8B
language backbone of InternVL2-2B. It was adapted by full-parameter
supervised fine-tuning for one epoch using approximately 500,000 publicly
sourced medical image--text examples, mixed with general-domain data at a
1:1 ratio. Unlike MedGemma, it does not include a separately trained
medical visual encoder.

\textit{Qwen2-VL to BioMed-Qwen2-VL.}
BioMed-Qwen2-VL-2B-Instruct~\cite{adamllm2024} retains the architecture of
Qwen2-VL-2B-Instruct~\cite{wang2024qwen2vl} and applies full-model medical
post-training. Its training material combines biomedical image--caption
pairs with visual instruction examples generated using a task synthesizer.
VQA-RAD was among the synthesizer's seed sources, although its test split
was excluded from model post-training. Indirect task-level exposure is
therefore possible and should be considered when interpreting results on
VQA-RAD.

\section{Medical VQA Dataset Details}
\label{supp:datasets}

% ----- tables/Table_S1_and_S2.tex: grouped full-width float -----
\begin{table*}[!t]
\caption{Architecture-matched base and medically adapted LVLMs.}
\label{tab:exp_models}
\centering
\small
\setlength{\tabcolsep}{4pt}
\renewcommand{\arraystretch}{1.12}
\begin{tabularx}{\textwidth}{@{}p{0.255\textwidth}p{0.19\textwidth}p{0.145\textwidth}rrX@{}}
\toprule
Model & Vision encoder & Language backbone & $L$ & $d$ & Medical adaptation \\
\midrule
Gemma-3-4B-IT & SigLIP-400M & Gemma 3 4B & 34 & 2560 & Base model \\
MedGemma-4B-IT & MedSigLIP-400M & Gemma 3 4B & 34 & 2560 & Encoder adaptation, continued pretraining, distillation, and RL \\
\midrule
InternVL2-2B & InternViT-300M-448px & InternLM2-1.8B & 24 & 2048 & Base model \\
Mini-InternVL2-2B-DA-Medical & InternViT-300M-448px & InternLM2-1.8B & 24 & 2048 & Full-parameter SFT with mixed medical and general data \\
\midrule
Qwen2-VL-2B-Instruct & Qwen2-VL ViT & Qwen2-1.5B & 28 & 1536 & Base model \\
BioMed-Qwen2-VL-2B-Instruct & Qwen2-VL ViT & Qwen2-1.5B & 28 & 1536 & Full-model post-training with biomedical captions and visual instructions \\
\bottomrule
\end{tabularx}
\par\smallskip
\begin{minipage}{\textwidth}\footnotesize
$L$ and $d$ denote the number of transformer blocks and hidden dimension
of the language backbone. MedSigLIP shares the SigLIP-400M architecture
but has medically adapted weights. SFT: supervised fine-tuning;
RL: reinforcement learning. The shortened family names Gemma,
InternVL2, and Qwen2-VL are used in the result tables.
\end{minipage}
\vspace{1.25em}
\caption{Dataset preparation and sample counts.}
\label{tab:exp_datasets}
\centering
\small
\setlength{\tabcolsep}{5pt}
\renewcommand{\arraystretch}{1.1}
\begin{tabular*}{\textwidth}{@{\extracolsep{\fill}}llrrrrr@{}}
\toprule
Dataset & Answer format & Initial & Filtered & Analyzed $N$ & Profiling & Evaluation \\
\midrule
SLAKE & English yes/no & 2,090 & 355 & 355 & 284 & 71 \\
VQA-RAD & Yes/no & 451 & 251 & 251 & 200 & 51 \\
PMC-VQA & Four options & 33,430 & 33,430 & 3,000 & 2,400 & 600 \\
OmniMedVQA & Four options & 88,996 & 82,082 & 4,085 & 3,268 & 817 \\
\bottomrule
\end{tabular*}
\par\smallskip
\begin{minipage}{\textwidth}\footnotesize
Counts refer to image--question pairs. Filtered samples meet image-availability and answer-format
requirements. All filtered SLAKE and VQA-RAD samples are analyzed;
PMC-VQA and OmniMedVQA are randomly subsampled. The last two columns
are the label-stratified BATCH profiling/evaluation split. Discrete PID
uses all $N$ analyzed samples.
\end{minipage}

\vspace{1.25em}
\caption{Prediction accuracy and selection of model--benchmark combinations for PID analysis.}
\label{tab:exp_accuracy}
\centering
\small
\setlength{\tabcolsep}{5pt}
\renewcommand{\arraystretch}{1.12}
\begin{tabular*}{\textwidth}{@{\extracolsep{\fill}}llrrrrr@{}}
\toprule
 & & \multicolumn{2}{c}{Accuracy (\%)} & \multicolumn{3}{c}{Accuracy change (pp)} \\
\cmidrule(lr){3-4}\cmidrule(lr){5-7}
Family & Benchmark & Base & Adapted & Average & Profiling & Evaluation \\
\midrule
Gemma & \textbf{SLAKE} & 60.39 & 82.75 & $+22.36$ & $+22.18$ & $+22.53$ \\
 & \textbf{VQA-RAD} & 49.78 & 78.22 & $+28.44$ & $+25.50$ & $+31.37$ \\
 & PMC-VQA & 33.29 & 25.34 & $-7.96$ & $-9.08$ & $-6.83$ \\
 & \textbf{OmniMedVQA} & 44.40 & 59.50 & $+15.11$ & $+16.62$ & $+13.59$ \\
\midrule
InternVL2 & SLAKE & 70.96 & 63.91 & $-7.05$ & $-8.45$ & $-5.64$ \\
 & \textbf{VQA-RAD} & 61.63 & 68.61 & $+6.98$ & $+12.00$ & $+1.96$ \\
 & \textbf{PMC-VQA} & 34.94 & 44.35 & $+9.42$ & $+11.00$ & $+7.83$ \\
 & \textbf{OmniMedVQA} & 61.32 & 68.56 & $+7.24$ & $+6.27$ & $+8.20$ \\
\midrule
Qwen2-VL & SLAKE & 63.91 & 64.44 & $+0.54$ & $+5.29$ & $-4.22$ \\
 & \textbf{VQA-RAD} & 53.45 & 58.68 & $+5.23$ & $+8.50$ & $+1.96$ \\
 & \textbf{PMC-VQA} & 45.09 & 46.06 & $+0.98$ & $+2.29$ & $-0.34$ \\
 & OmniMedVQA & 69.54 & 68.15 & $-1.40$ & $-2.54$ & $-0.25$ \\
\bottomrule
\end{tabular*}
\par\smallskip
\begin{minipage}{\textwidth}\footnotesize
Base and adapted accuracies are the unweighted means of the profiling-
and evaluation-split accuracies. Changes are adapted minus base.
Bold benchmark names identify the eight retained combinations. 
\end{minipage}
\end{table*}
% ----- End tables/Table_S1_and_S2.tex -----

\subsection{Benchmark Construction and Characteristics}

\textit{SLAKE.}
SLAKE~\cite{liu2021slake} is a bilingual medical VQA benchmark containing
642 medical images and 14,028 English and Chinese question--answer pairs.
Its images include 179 chest radiographs and 463 two-dimensional slices
selected from CT and MRI volumes, covering several anatomical regions.
The benchmark incorporates semantic annotations for 39 organ categories
and 12 disease categories, segmentation masks, object bounding boxes,
and a medical knowledge graph containing 5,232 bilingual triples.
Medical annotators formulated questions using templates and manual editing,
with questions categorized as visually grounded or knowledge-based. Their
content includes anatomy, abnormality, position, shape, and imaging modality.

\textit{VQA-RAD.}
VQA-RAD~\cite{lau2018vqarad} comprises 315 radiological images and 3,515
question--answer pairs drawn from the MedPix image collection. The images
cover head, chest, and abdominal examinations, including X-ray, CT, and
MRI. Unlike largely template-generated datasets, its questions were
written and checked by clinical professionals against individual images.
The benchmark includes open-ended and closed-ended questions spanning
11 categories, including abnormality, organ system, lesion presence,
location, and size. This question-authoring process yields relatively
varied clinical phrasing.

\textit{PMC-VQA.}
PMC-VQA~\cite{zhang2023pmcvqa} is built from images and figure captions
in open-access articles in PubMed Central. Its published collection
contains 149,075 images and 226,946 question--answer pairs. Images range
from radiological and pathological findings to microscopy, biomedical
plots, and multipanel scientific figures. Questions, correct options,
and distractors are generated from article captions, followed by a
multistage screening procedure. In particular, text-only answerability
screening removes some questions solvable without the image, while an
additional check excludes questions whose required evidence is not
available from the figure itself. This construction process differs from
the clinician-authored questions in VQA-RAD and from classification-derived
questions in OmniMedVQA.

\textit{OmniMedVQA.}
OmniMedVQA~\cite{hu2024omnimedvqa} aggregates 118,010 images and
127,995 question--answer pairs from 73 medical image datasets,
covering 12 imaging modalities and more than 20 anatomical regions.
Tasks include modality and anatomical recognition, disease identification,
lesion grading, and other image-derived attribute questions. Questions
are constructed from source labels and metadata, with an LLM used to
rephrase prompts and generate distractor options, followed by human
inspection. Its publicly accessible portion comprises 42 constituent
datasets, with 82,059 images and 88,996 question--answer pairs spanning
such modalities as CT, MRI, radiography, ultrasound, dermoscopy,
microscopy, fundus photography, and optical coherence tomography.

\subsection{Sample Harmonization, Filtering, and Partitioning}

We construct a common finite-choice evaluation format from each source
test set. Samples with missing or unreadable images are removed, and
reference answers must map unambiguously to the available answer labels.

For SLAKE, we use English questions with yes/no answers; for VQA-RAD,
we retain yes/no questions irrespective of their other question
categories. For PMC-VQA and OmniMedVQA, we require four complete answer
options and a reference answer mapped to one of the labels
$\{A,B,C,D\}$. Answer labels are represented using model-specific,
single-token vocabulary choices, so the predictive distribution is
restricted to the same finite answer space for each comparison. For OmniMedVQA, unavailable or restricted-access subsets are excluded;
these include AIROGS, Messidor-2, and LC25000. All eligible SLAKE and
VQA-RAD examples are retained, whereas PMC-VQA and OmniMedVQA are
randomly subsampled to manage the computational demands of multiple
model checkpoints, masking conditions, and layerwise readouts. 

For the neural BATCH experiment, samples are partitioned by reference
answer into approximately 80\% profiling and 20\% evaluation sets.
Profiling observations are used for Gaussian masking statistics and
estimator parameter fitting; evaluation observations do not enter
gradient updates and are used to assess the objective and select
parameter states under the evaluation-loss criterion. Discrete BROJA
instead constructs empirical distributions using the full analysis set.
Table~\ref{tab:exp_datasets} distinguishes each benchmark's original
source test pool, the count after filtering, and the final analysis set.

\section{Prediction Accuracy and Analysis-Set Selection}
\label{supp:model_performance}

Table~\ref{tab:exp_accuracy} provides all 12 base/adapted comparisons
and the separate accuracy changes on the profiling and evaluation splits.
The main PID analysis retains the eight combinations shown in bold.
Among the nine combinations with positive mean accuracy changes,
Qwen2-VL/SLAKE was excluded because its small overall gain coincided
with a larger decline on the evaluation split.

\FloatBarrier
\section{BATCH Optimization and Numerical Diagnostics}
\label{supp:batch_reliability}

We provide additional analyses of BATCH optimization
behavior and numerical feasibility to support the
reliability assessment in the main manuscript.
The main evaluation uses eight optimization epochs,
while an extended experiment of 100 epochs is conducted
to examine longer-term optimization behavior.
Parameter states are selected separately using
profiling loss and evaluation loss, following the
criteria described in the main manuscript.

\begin{figure}[!t]
\centering
\includegraphics[width=\linewidth]
{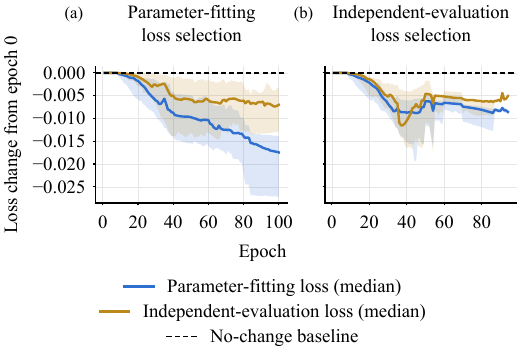}
\caption{Extended BATCH optimization trajectories
over 100 epochs under (a) profiling-loss-based and
(b) evaluation-loss-based parameter-state selection.
Curves show the median changes in profiling loss
(blue) and evaluation loss (orange) relative to
initialization, with shaded 95\% confidence intervals.
The dashed line indicates no improvement.}
\label{fig:supp_batch_loss}
\end{figure}

Fig.~\ref{fig:supp_batch_loss} presents the extended
optimization trajectories relative to initialization.
Under profiling-loss-based selection, the profiling
loss decreases progressively, whereas the evaluation
loss shows a smaller improvement and gradually
stabilizes. Under evaluation-loss-based selection,
both losses initially decrease but subsequently
fluctuate, with the evaluation loss partially
rebounding. These patterns suggest that extending
optimization does not necessarily yield sustained
improvements on held-out samples.

\begin{figure}[!t]
\centering
\includegraphics[width=\linewidth]
{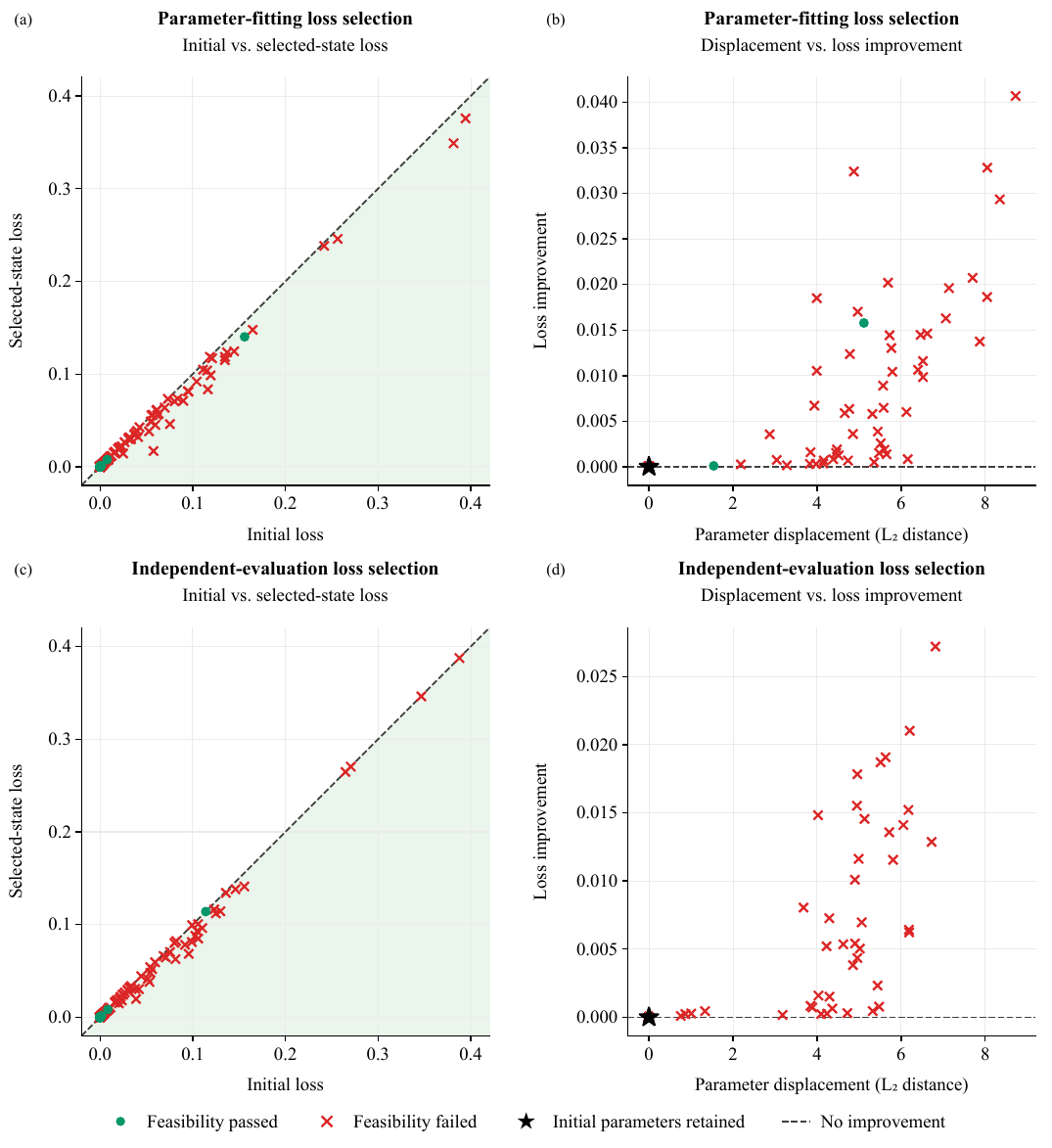}
\caption{BATCH optimization effectiveness and numerical
feasibility under (a,b) profiling-loss-based and
(c,d) evaluation-loss-based parameter-state selection.
Panels (a,c) compare selected-state losses with
initial losses, while panels (b,d) show loss
improvement against the $L_2$ parameter displacement.
Green circles and red crosses indicate numerically
feasible and infeasible solutions, respectively.
Black stars indicate retention of the initial
parameter state, and dashed lines denote no improvement.}
\label{fig:supp_batch_optimization}
\end{figure}

Fig.~\ref{fig:supp_batch_optimization} further examines
optimization effectiveness across individual estimation
tasks under the main evaluation settings.
Panels (a) and (c) compare the losses at initialization
and at the selected parameter state, while panels
(b) and (d) relate loss improvement to parameter
displacement from initialization.
Many tasks exhibit limited improvement, even when
the selected parameters differ substantially from
their initial values. Moreover, several tasks
showing reduced losses fail the numerical feasibility
checks, indicating that optimization improvement
alone does not guarantee a valid coupling.

\begin{figure}[!t]
\centering
\includegraphics[width=\linewidth]
{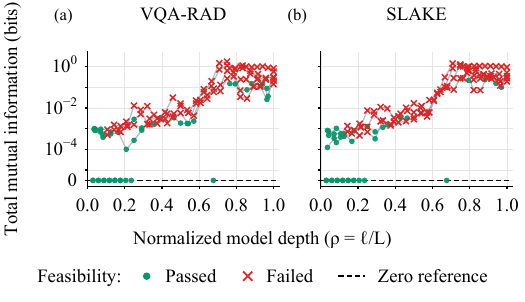}
\caption{Layerwise total-information estimates from
BATCH and their numerical feasibility on
(a) VQA-RAD and (b) SLAKE.
The horizontal axis represents normalized transformer
depth, and the vertical axis shows total information
in bits on a logarithmic scale for positive values.
Green circles indicate feasible estimates, red
crosses indicate infeasible estimates, and degenerate
zero-valued solutions are displayed on a separate
zero baseline.}
\label{fig:supp_batch_feasibility}
\end{figure}

Numerical feasibility is evaluated independently
through source--target marginal preservation and
Sinkhorn convergence, as defined in the main Method.
Fig.~\ref{fig:supp_batch_feasibility} illustrates
the corresponding results along transformer depth.
Numerically infeasible estimates occur across
multiple layers, including regions where the
estimated total information follows relatively
smooth trajectories. Degenerate zero-valued
solutions are shown separately.

Together, these diagnostics show that 
the reliable interpretation of BATCH estimates therefore
requires explicit verification of marginal constraints
and optimization convergence.

\section{Discrete BROJA Sensitivity and Bootstrap Procedure}
\label{supp:discrete_robustness}

\subsection{Parameter Sensitivity}

We assess the robustness of discrete BROJA using
Gemma-3-4B-IT and MedGemma-4B-IT on SLAKE and VQA-RAD,
considering PCA dimensions
$d_{\mathrm{PCA}}\in\{40,80,160\}$ and
numbers of clusters $k\in\{8,16,32\}$.
Differences between configurations are quantified using
the four-component layerwise PID profile distance
defined in the main Method.

For the single-parameter analysis, we vary either
$d_{\mathrm{PCA}}$ or $k$ while holding the other
parameter, model, and dataset fixed.
Each parameter is evaluated across 12 settings,
comprising two models, two datasets, and three values
of the fixed parameter.
Within each setting, we calculate the mean profile
distance between a candidate value and the other
two values, then average these distances across
the 12 settings.
Table~\ref{tab:exp_sensitivity} reports the resulting
mean distances and the number of settings in which
each candidate achieves the smallest distance. We further compare all nine joint configurations of
$d_{\mathrm{PCA}}$ and $k$.
For each model--dataset combination, the distance
from a given configuration to the other eight
configurations is averaged, followed by aggregation
across the four model--dataset combinations.
The results are reported in
Table~\ref{tab:exp_sensitivity_joint}.

\begin{table}[!htbp]
\caption{Single-parameter sensitivity of discrete BROJA
to PCA dimensionality and the number of clusters.}
\label{tab:exp_sensitivity}
\centering
\small
\setlength{\tabcolsep}{3pt}
\renewcommand{\arraystretch}{1.12}
\begin{tabular*}{\linewidth}
{@{\extracolsep{\fill}}lrrr@{}}
\toprule
Parameter & Value & Distance (bits) & Min. count \\
\midrule
$d_{\mathrm{PCA}}$ & 40 & 0.005508 & 7 \\
 & 80 & 0.005972 & 2 \\
 & 160 & 0.006145 & 3 \\
\midrule
$k$ & 8 & 0.021633 & 0 \\
 & 16 & 0.015410 & 12 \\
 & 32 & 0.021469 & 0 \\
\bottomrule
\end{tabular*}
\par\smallskip
\begin{minipage}{\linewidth}
\footnotesize
Distances are averaged across 12 settings for each
parameter. Min. count denotes the number of settings
in which a candidate yields the smallest mean
distance to the other two values.
\end{minipage}
\end{table}

\begin{table}[!htbp]
\caption{Sensitivity of discrete BROJA across joint
PCA dimensionality and cluster configurations.}
\label{tab:exp_sensitivity_joint}
\centering
\small
\setlength{\tabcolsep}{5pt}
\renewcommand{\arraystretch}{1.12}
\begin{tabular*}{\linewidth}
{@{\extracolsep{\fill}}rrr@{}}
\toprule
$d_{\mathrm{PCA}}$ & $k$ & Distance (bits) \\
\midrule
40 & 16 & 0.012873 \\
80 & 16 & 0.012952 \\
160 & 16 & 0.013884 \\
160 & 32 & 0.016861 \\
40 & 8 & 0.017416 \\
160 & 8 & 0.017463 \\
80 & 8 & 0.017559 \\
80 & 32 & 0.017704 \\
40 & 32 & 0.017857 \\
\bottomrule
\end{tabular*}
\par\smallskip
\begin{minipage}{\linewidth}
\footnotesize
Values are mean layerwise PID profile distances
between each configuration and the other eight
configurations, averaged across the four
model--dataset combinations.
\end{minipage}
\end{table}

\subsection{Paired Bootstrap Uncertainty Assessment}

For each model--dataset combination, visual and
textual source representations are standardized
separately, reduced by PCA, and discretized using
$k$-means. These transformations are fitted once
on the complete analysis set for each model and
remain fixed during bootstrap resampling. We perform 200 paired bootstrap replicates,
resampling the same image--question indices with
replacement for the base and medically adapted
models. For each replicate, the empirical joint
distributions are reconstructed from the resampled
categorical source states and model-selected answer
labels, and the PID components are re-estimated.
For correctness-conditioned analyses, resampling
is restricted to the corresponding group defined
by the two models' final-answer correctness. PID estimates obtained from the complete analysis
set are retained as point estimates, while the
2.5th and 97.5th percentiles of the bootstrap
estimates define the 95\% confidence intervals.
The resulting intervals quantify sampling
uncertainty conditional on the fitted
discretization mappings.

\FloatBarrier
\section{Additional Numerical Results}
\label{supp:additional_results}

\subsection{Absolute Final-Output PID Estimates}

The absolute final-output component estimates, rather than only
their normalized proportions or adapted-minus-base differences,
are provided in Table~\ref{tab:supp_final_layer_levels}. Each row
corresponds to a single model checkpoint and benchmark, with
uncertainty reported for the individual component estimates.

% ----- tables/Table_S6.tex -----
\begin{table*}[!t]
\caption{Absolute final-output PID estimates with bootstrap uncertainty.}
\label{tab:supp_final_layer_levels}
\centering
\footnotesize
\setlength{\tabcolsep}{4.4pt}
\renewcommand{\arraystretch}{1.10}
\begin{tabular*}{\textwidth}{@{\extracolsep{\fill}}llrllll@{}}
\toprule
Benchmark & Model & $I_{\mathrm{tot}}$ & $R$ & $U_V$ & $U_T$ & $S$ \\
\midrule
\multicolumn{7}{@{}l}{\emph{Gemma 3 / MedGemma}} \\
SLAKE & Base & 0.424 & $0.100\pm0.053$ & $0.006\pm0.012$ & $0.158\pm0.066$ & $0.161\pm0.059$ \\
 & Adapted & 0.441 & $0.080\pm0.045$ & $0.004\pm0.009$ & $0.162\pm0.069$ & $0.195\pm0.061$ \\
\addlinespace[2pt]
VQA-RAD & Base & 0.379 & $0.150\pm0.062$ & $0.027\pm0.028$ & $0.040\pm0.041$ & $0.161\pm0.062$ \\
 & Adapted & 0.353 & $0.161\pm0.066$ & $0.029\pm0.028$ & $0.041\pm0.042$ & $0.122\pm0.054$ \\
\addlinespace[2pt]
OmniMedVQA & Base & 0.600 & $0.185\pm0.019$ & $0.029\pm0.009$ & $0.234\pm0.022$ & $0.152\pm0.016$ \\
 & Adapted & 0.446 & $0.116\pm0.015$ & $0.010\pm0.005$ & $0.165\pm0.019$ & $0.155\pm0.017$ \\
\midrule
\multicolumn{7}{@{}l}{\emph{InternVL2 / Mini-InternVL-Med}} \\
VQA-RAD & Base & 0.609 & $0.195\pm0.086$ & $0.052\pm0.042$ & $0.144\pm0.077$ & $0.218\pm0.062$ \\
 & Adapted & 0.595 & $0.213\pm0.078$ & $0.065\pm0.059$ & $0.026\pm0.044$ & $0.291\pm0.061$ \\
\addlinespace[2pt]
PMC-VQA & Base & 0.517 & $0.035\pm0.009$ & $0.018\pm0.011$ & $0.056\pm0.017$ & $0.408\pm0.028$ \\
 & Adapted & 0.517 & $0.032\pm0.009$ & $0.016\pm0.011$ & $0.037\pm0.013$ & $0.432\pm0.028$ \\
\addlinespace[2pt]
OmniMedVQA & Base & 0.328 & $0.071\pm0.012$ & $0.013\pm0.008$ & $0.093\pm0.015$ & $0.151\pm0.017$ \\
 & Adapted & 0.320 & $0.076\pm0.012$ & $0.012\pm0.007$ & $0.084\pm0.014$ & $0.147\pm0.017$ \\
\midrule
\multicolumn{7}{@{}l}{\emph{Qwen2-VL / BioMed-Qwen2-VL}} \\
VQA-RAD & Base & 0.434 & $0.142\pm0.052$ & $0.038\pm0.051$ & $0.005\pm0.025$ & $0.249\pm0.076$ \\
 & Adapted & 0.424 & $0.132\pm0.057$ & $0.048\pm0.051$ & $0.015\pm0.024$ & $0.230\pm0.069$ \\
\addlinespace[2pt]
PMC-VQA & Base & 0.525 & $0.041\pm0.010$ & $0.017\pm0.011$ & $0.047\pm0.015$ & $0.420\pm0.027$ \\
 & Adapted & 0.537 & $0.037\pm0.010$ & $0.017\pm0.010$ & $0.051\pm0.015$ & $0.431\pm0.027$ \\
\bottomrule
\end{tabular*}
\par\smallskip
\begin{minipage}{\textwidth}
\footnotesize
All values are in bits. The displayed $\pm$ quantities reproduce the
reported half-widths of observation-level 95\% bootstrap intervals for
individual PID components (200 replicates). They are not intervals for the
paired changes between base and adapted models. The point estimates are
computed on the full, non-resampled analysis sets. Minor discrepancies in
component sums reflect rounding.
\end{minipage}
\end{table*}

% ----- End tables/Table_S6.tex -----

\subsection{Per-Combination Layerwise Changes}

Table~\ref{tab:exp_depth_changes} provides the per-combination
information changes underlying the interval-level summaries in
the main text. It reports both absolute changes and proportional
changes to distinguish changes in total information from changes
in information composition. Values are aggregated across layers
within each combination before calculating cross-combination
summaries.

% ----- tables/Table_S7.tex -----
\begin{table*}[!ht]
\caption{Changes in intermediate- and deep-layer information profiles after adaptation.}
\label{tab:exp_depth_changes}
\centering
\small
\setlength{\tabcolsep}{3.3pt}
\renewcommand{\arraystretch}{1.1}
\begin{tabular*}{\textwidth}{@{\extracolsep{\fill}}llrrrrrrrr@{}}
\toprule
 & & \multicolumn{2}{c}{$Q_2$ (bits)} & \multicolumn{2}{c}{$Q_4$ (bits)} & \multicolumn{4}{c}{$Q_4$ composition (pp)} \\
\cmidrule(lr){3-4}\cmidrule(lr){5-6}\cmidrule(lr){7-10}
Family & Benchmark & $\Delta I_{\mathrm{tot}}$ & $\Delta S$ & $\Delta I_{\mathrm{tot}}$ & $\Delta S$ & $\Delta p_R$ & $\Delta p_{U_V}$ & $\Delta p_{U_T}$ & $\Delta p_S$ \\
\midrule
Gemma & SLAKE & $0.000$ & $0.000$ & $+0.269$ & $+0.115$ & $-4.88$ & $-0.34$ & $+5.41$ & $-0.19$ \\
 & VQA-RAD & $0.000$ & $0.000$ & $+0.287$ & $+0.146$ & $-10.42$ & $-0.69$ & $+7.31$ & $+3.81$ \\
 & OmniMedVQA & $-0.014$ & $-0.003$ & $+0.159$ & $+0.084$ & $-11.93$ & $+0.61$ & $-3.95$ & $+15.28$ \\
\midrule
InternVL2 & VQA-RAD & $-0.041$ & $-0.008$ & $+0.196$ & $+0.149$ & $-2.41$ & $+5.20$ & $-13.25$ & $+10.46$ \\
 & PMC-VQA & $-0.139$ & $-0.095$ & $+0.013$ & $+0.018$ & $-0.13$ & $-0.40$ & $-0.94$ & $+1.47$ \\
 & OmniMedVQA & $-0.191$ & $-0.082$ & $-0.008$ & $+0.003$ & $+1.52$ & $+0.43$ & $-4.03$ & $+2.09$ \\
\midrule
Qwen2-VL & VQA-RAD & $-0.006$ & $-0.002$ & $-0.004$ & $+0.010$ & $-5.63$ & $-5.59$ & $+5.05$ & $+6.16$ \\
 & PMC-VQA & $-0.104$ & $-0.100$ & $+0.021$ & $+0.047$ & $-1.25$ & $-0.68$ & $-7.18$ & $+9.11$ \\
\midrule
\multicolumn{2}{l}{\textbf{Overall mean}} & $\mathbf{-0.062}$ & $\mathbf{-0.036}$ & $\mathbf{+0.117}$ & $\mathbf{+0.071}$ & $\mathbf{-4.39}$ & $\mathbf{-0.18}$ & $\mathbf{-1.45}$ & $\mathbf{+6.02}$ \\
\multicolumn{2}{l}{Positive combinations} & 0/8 & 0/8 & 6/8 & 8/8 & 1/8 & 3/8 & 3/8 & 7/8 \\
\bottomrule
\end{tabular*}
\par\smallskip
\begin{minipage}{\textwidth}\footnotesize
$Q_2$ and $Q_4$ denote relative-depth intervals $(0.25,0.50]$ and
$(0.75,1.00]$. All changes are medically adapted minus base. Absolute
information changes (bits) average all corresponding layers in an interval.
Component-proportion changes (percentage points) average only layers where
both models have more than 0.01 bits of total information. Overall means
weight the eight combinations equally. The last row gives the number of
combinations with a strictly positive change.
\end{minipage}
\end{table*}

% ----- End tables/Table_S7.tex -----

\end{document}